\pdfoutput=1

\documentclass{article}

\usepackage{microtype}
\usepackage{graphicx}
\usepackage{subcaption}
\usepackage{booktabs}
\usepackage{tabularx}
\usepackage{multirow}
\usepackage{pifont}
\usepackage{enumitem}
\usepackage{etoolbox}
\usepackage[table]{xcolor}
\usepackage{listings}
\usepackage{tcolorbox}
\tcbuselibrary{breakable,listings}
\newcolumntype{C}{>{\centering\arraybackslash}X}
\newcolumntype{W}{!{\color{white}\vrule width 1.0pt}}
\usepackage{hyperref}

\usepackage[preprint]{icml2027}

\usepackage{amsmath}
\usepackage{amssymb}
\usepackage{mathtools}
\usepackage{amsthm}
\usepackage{thm-restate}
\usepackage[capitalize,noabbrev]{cleveref}

\newtheoremstyle{icmlplain}{8pt}{2pt}{\itshape}{}{\bfseries}{.}{0.5em}{}
\theoremstyle{icmlplain}

\theoremstyle{definition}

\theoremstyle{remark}

\definecolor{orkernelbg}{RGB}{242, 242, 242}
\definecolor{gaincolor}{RGB}{0, 174, 102}
\definecolor{losscolor}{RGB}{240, 86, 78}
\definecolor{zerocolor}{RGB}{150, 150, 150}
\definecolor{subhdr}{RGB}{77, 77, 77}

\newcommand{\iup}[1]{\raisebox{-0.22ex}{\fontsize{5.8}{6.8}\selectfont\textcolor{gaincolor}{$\uparrow$#1}}}
\newcommand{\idn}[1]{\raisebox{-0.22ex}{\fontsize{5.8}{6.8}\selectfont\textcolor{losscolor}{$\downarrow$#1}}}
\newcommand{\igain}[1]{\raisebox{-0.22ex}{\fontsize{5.8}{6.8}\selectfont\textcolor{gaincolor}{$\uparrow$#1}}}
\newcommand{\biup}[1]{\raisebox{-0.22ex}{\fontsize{5.8}{6.8}\selectfont\textcolor{gaincolor}{$\uparrow$#1}}}
\newcommand{\bidn}[1]{\raisebox{-0.22ex}{\fontsize{5.8}{6.8}\selectfont\textcolor{losscolor}{$\downarrow$#1}}}
\newcommand{\bizero}{\raisebox{-0.22ex}{\fontsize{5.8}{6.8}\selectfont\textcolor{zerocolor}{\hspace{0.16em}0.0}}}
\newcommand{\orkernel}{\mbox{\textsc{OR-Kernel}}}

\definecolor{algcomment}{RGB}{0, 20, 115}

\newtcblisting{promptbox}[1]{
  breakable,
  colback=black!2,
  colframe=black!30,
  colbacktitle=black!8,
  coltitle=black,
  fonttitle=\footnotesize\bfseries,
  title=#1,
  arc=2pt,
  boxrule=0.5pt,
  top=3pt,
  bottom=3pt,
  left=6pt,
  right=6pt,
  toptitle=2.5pt,
  bottomtitle=2.5pt,
  before skip=5pt,
  after skip=5pt,
  listing only,
  listing options={
    basicstyle=\ttfamily\scriptsize\linespread{1.02}\selectfont,
    breaklines=true,
    breakatwhitespace=true,
    breakindent=0pt,
    columns=fullflexible,
    keepspaces=true,
    showstringspaces=false,
    literate={—}{{\normalfont\textemdash}}1 {–}{{\normalfont\textendash}}1
  }
}
\renewcommand{\algorithmicrequire}{\textbf{Input:}}
\renewcommand{\algorithmicensure}{\textbf{Output:}}
\renewcommand{\algorithmiccomment}[1]{\hfill\textcolor{algcomment}{$\triangleright$~\textit{#1}}}
\newcommand{\algstage}[1]{\item[]\textcolor{algcomment}{\textit{// #1}}}
\makeatletter
\patchcmd{\ALC@item}{\hbox to\labelwidth {\unhbox\@tempboxa}}{\hbox to\labelwidth {\hss\unhbox\@tempboxa}}{}{}
\makeatother

\icmltitlerunning{Is Optimal Status Enough? Incremental Polyhedral Diagnostics for Optimization Modeling with LLMs}

\begin{document}

\twocolumn[
  \icmltitle{Is Optimal Status Enough? Incremental Polyhedral Diagnostics\\for Optimization Modeling with LLMs}

  \icmlsetsymbol{equal}{*}

  \begin{icmlauthorlist}
    \icmlauthor{Qing-Yuan Shi}{nku_ai}
    \icmlauthor{Congcong Bo}{nku_fin}
    \icmlauthor{Zhi-Hui Zhan}{nku_ai}
  \end{icmlauthorlist}

  \icmlaffiliation{nku_ai}{College of Artificial Intelligence, Nankai University, China.}
  \icmlaffiliation{nku_fin}{School of Finance, Nankai University, China}
  \icmlcorrespondingauthor{Zhi-Hui Zhan}{apollozhan@163.com}

  \icmlkeywords{Optimization Modeling, Operations Research, Large Language Models, Mathematical Programming, Polyhedral Diagnostics}

  \vskip 0.3in
]

\printAffiliationsAndNotice{}

\begin{abstract}
A solver can return \textsc{Optimal} for a wrong optimization model. Existing large language model (LLM) methods assemble complete scripts in text space and check only the terminal status, missing silent errors and failing to localize faulty constraints: $71.4\%$ of zero-shot failures return a wrong finite optimum, and iterative repair fixes none of them. We introduce \orkernel{}, a training-free kernel that shifts diagnostics from text review to the polyhedral structure of the evolving model. From a base skeleton and constraint plan, \orkernel{} pushes blocks onto a live push/pop stack and uses standard solver queries (LP cut margins, extreme rays, and irreducible inconsistent subsystems) for local repair. An event-driven gate triggers terminal auditing only on formal alerts (Big-$M$ bleed, non-convex cones, or missing integrality), with a no-regression guard preserving valid solutions. Across eight benchmarks and six LLMs, \orkernel{} (1)~reaches $82.1\%$ Macro and $85.5\%$ Micro Pass@1 on DeepSeek-V4.1-Flash, outperforming all baselines; (2)~uses $1.16\times$ output tokens while skipping terminal audit calls on $83.9\%$ of instances; and (3)~improves six backbones by $+6.0$ to $+15.9$ Macro points, with Qwen3.5-9B matching fine-tuned SIRL~(32B).
\end{abstract}

\section{Introduction}
\label{sec:intro}

Mathematical optimization supports operational decisions in logistics, production planning, scheduling, and energy systems~\citep{bertsimas1997introduction,williams2013model}. Although modern solvers such as Gurobi and COPT solve linear, mixed-integer, and conic programs reliably, translating a natural-language problem into a valid mathematical model and executable code still requires domain expertise. Large language models (LLMs) can automate this translation from text to solver code, lowering the barrier to building and deploying optimization models~\citep{ramamonjison2023nl4opt,ahmaditeshnizi2024optimus}.

\begin{figure}[t]
\centering
\includegraphics[width=\columnwidth]{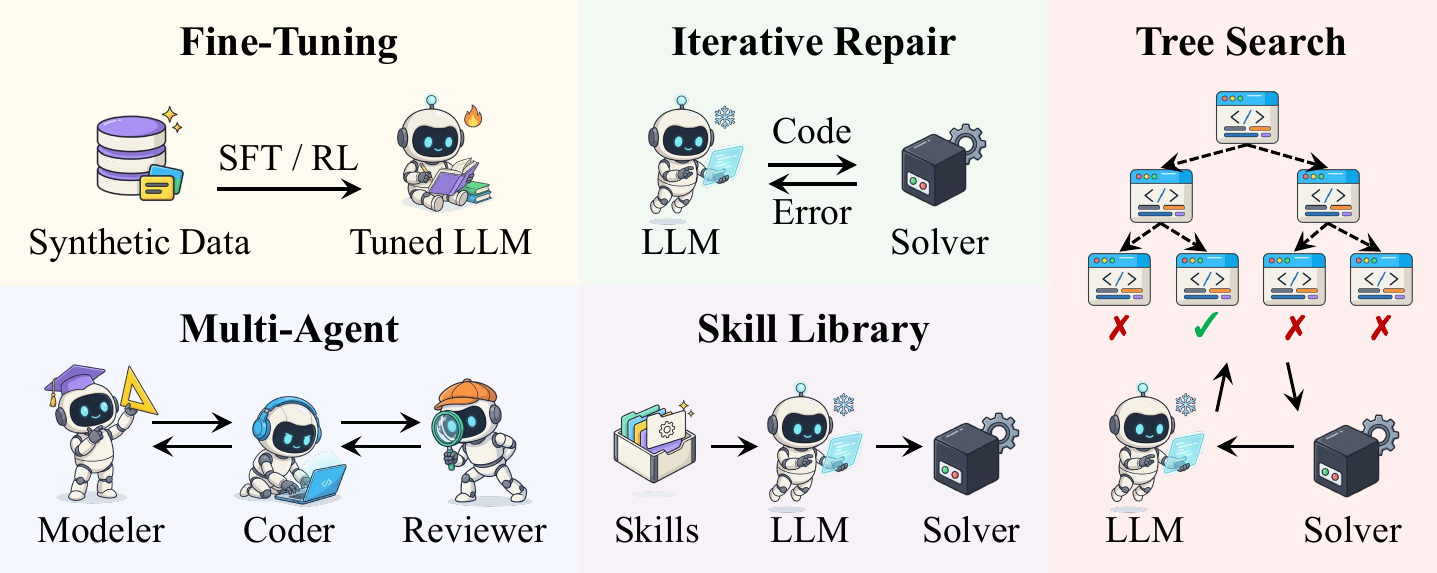}
\vskip -0.06in
\caption{Existing paradigms for LLM optimization modeling.}
\label{fig:paradigms}
\vskip -0.1in
\end{figure}

Recent work on LLM optimization modeling~\citep{xiao2025survey} follows five main paradigms, summarized in \cref{fig:paradigms}. (1)~\textit{Fine-tuning} updates model weights via supervised or reinforcement learning on synthetic optimization datasets~\citep{huang2024orlm,lu2025optmath,chen2025sirl,steporlm2025}. The other four keep the LLM frozen. (2)~\textit{Iterative repair} revises complete scripts from runtime tracebacks and solver status~\citep{chen2024selfdebug}. (3)~\textit{Multi-agent} frameworks split extraction, formulation, coding, and review across specialized roles~\citep{xiao2024chain,ahmaditeshnizi2024optimusicml,ahmaditeshnizi2024optimus}. (4)~\textit{Skill libraries} retrieve and refine reusable modeling rules across tasks~\citep{kong2026alphaopt,zhao2026optiskill}. (5)~\textit{Tree search} branches over candidate formulations or hierarchical modeling trees to select solver-verified solutions~\citep{astorga2025autoformulation,li2025solverllm,liu2025optitree}. Each paradigm reports gains over direct zero-shot prompting.

Despite these differences, most existing methods share a common design: they build the entire model in text space and use the solver as a final judge that returns a termination status after a complete script is assembled. This design causes two difficulties.
\textbf{First, optimal status does not certify the model (Dilemma~1).} An LLM-generated script can compile and terminate with solver status \textsc{Optimal} while encoding the wrong feasible region, due to inverted or vacuous inequalities, loose Big-$M$ constants that leak integrality tolerance, or non-convex conic expressions. Of $325$ zero-shot failures in our experiments, $232$ ($71.4\%$) return a wrong finite optimum, and Self-Debugging fixes none of them because it triggers only on runtime errors or non-optimal status (\cref{sec:exp_analysis}).
\textbf{Second, status arrives only after the full model is built (Dilemma~2).} A failed status does not show which constraint caused the failure. Multi-agent, skill-library, and tree-search pipelines insert multiple LLM steps before the first solver call. Early mistakes such as dropped constraints or mismatched templates propagate into the final script. Multi-agent and tree-search baselines therefore raise token cost and regress on $75$ to $102$ instances that Zero-Shot solves (\cref{sec:exp_main,sec:exp_analysis}).
In short, optimal status is too coarse to certify a model and arrives too late to locate an error. Yet an optimization model carries more structure than its status: its linear constraints define a polyhedron, and standard solver queries can test each new block against it.

We instead shift diagnostics inward, from external text review to the internal algebraic and polyhedral structure of the evolving model, using standard solver queries to expose defects during construction. We propose \orkernel{}, a training-free kernel that replaces one-shot script generation with incremental polyhedral construction on a live solver stack (\cref{fig:framework}). Across three stages, \orkernel{} builds the feasible region block by block. In Stage~1, a frozen LLM extracts parameters, declares decision variables and the objective in a base skeleton, and outputs an ordered plan of constraint blocks. In Stage~2, the kernel pushes each block onto the live stack and runs exact algebraic checks: LP-relaxation cut margins detect redundant blocks, extreme rays track remaining unbounded directions, and irreducible inconsistent subsystems (IIS) trace infeasibility to the conflicting blocks. Faulty blocks are popped and revised locally while verified blocks stay intact on the stack. Each error is thus caught at the block that introduces it, before later blocks build on it (Dilemma~2). In Stage~3, the kernel checks the completed model for silent defects, including Big-$M$ tolerance bleed via exact integer rounding, continuous variables with missing integrality, and non-convex cones, while extracting dual sensitivities for diagnosis (Dilemma~1). An event-driven gate triggers terminal repair only when formal alerts fire, and a no-regression guard rejects any patch that degrades a clean optimal solution.

We evaluate \orkernel{} across eight LP, MILP, QP, SOCP, and NLP benchmarks on six open-weight and frontier LLMs. On DeepSeek-V4.1-Flash, \orkernel{} reaches $82.1\%$ Macro and $85.5\%$ Micro Pass@1 at $1.16\times$ zero-shot output tokens, outperforming fine-tuned and training-free baselines. Across six backbones with fixed settings, it raises Macro Pass@1 by $+6.0$ to $+15.9$ points, and a 9B open-weight model matches fine-tuned 32B SIRL. Relative to Zero-Shot, it rescues $44$ hard and $72$ silent failures with $29$ regressions, spending $186.5\,\mathrm{ms}$ of solver time per instance.

Our main contributions are summarized as follows:
\begin{itemize}[leftmargin=*, labelsep=0.45em, itemsep=2pt, topsep=3pt, parsep=0pt, partopsep=0pt]
\item[\ding{182}] \textbf{\textit{Paradigm Reformulation.}} We shift optimization modeling from stateless script generation, judged by text review and final status, to incremental polyhedral construction in a live solver, backed by properties on LP cut redundancy, causal IIS localization, and exact integer rounding.
\item[\ding{183}] \textbf{\textit{Practical Solution.}} We build \orkernel{}, a training-free three-stage kernel coupling a stateful push/pop stack with exact algebraic checks from standard solver queries, an event-driven audit gate, and a no-regression guard that keeps verified constraints intact.
\item[\ding{184}] \textbf{\textit{Experimental Evaluation.}} We evaluate \orkernel{} across eight benchmarks and six backbones against fine-tuned and training-free baselines. Ablations, nine-seed scaling, and error analysis show that gains come from incremental checks, solver feedback, and terminal auditing.
\end{itemize}

\section{Related Work}
\label{sec:related}

\paragraph{Fine-Tuned LLMs.}
One line of work adapts open-weight LLMs to optimization modeling through synthetic data generation and post-training. Supervised fine-tuning builds domain corpora via self-instruction, five-element formulation schemas, reverse back-translation, evolutionary instance generation, or bidirectional synthesis~\citep{huang2024orlm,jiang2025llmopt,yang2025optibench,li2025milpevolve,lu2025optmath,ma2026llamoco}. Following RL with verifiable rewards~\citep{guo2025deepseekr1}, recent methods train on solver-verified outcomes, explicit modeling strategies, or generative process supervision~\citep{chen2025sirl,ding2026orr1,zhao2026sage,steporlm2025}. Although these models perform well on familiar templates, they require large training corpora, remain tied to a fixed backbone, and often degrade on complex out-of-distribution formulations. In contrast, \orkernel{} is training-free and works with any frozen LLM.

\paragraph{Inference-Time Frameworks.}
Training-free methods instead structure reasoning around frozen LLMs. Building on chain-of-thought prompting~\citep{wei2022cot} and early entity-extraction or interactive pipelines~\citep{ramamonjison2022augmenting,ramamonjison2023nl4opt,li2023optiguide}, multi-agent systems split parameter extraction, formulation, coding, and review across specialized roles~\citep{xiao2024chain,ahmaditeshnizi2024optimusicml,ahmaditeshnizi2024optimus,thind2026optimai}. Search-based frameworks extend tree-structured reasoning~\citep{yao2023tot} with Monte Carlo or reward-guided search over candidate formulations~\citep{astorga2025autoformulation,li2025solverllm,zhou2026semopt}, or retrieve subproblem thoughts from hierarchical modeling trees~\citep{liu2025optitree}. Skill-library methods accumulate and retrieve reusable modeling rules across problems~\citep{kong2026alphaopt,zhao2026optiskill}. Across these frameworks, intermediate steps still operate in text space without live solver state, so extraction omissions, handoff errors, or mismatched templates propagate into the final script before the solver runs.

\paragraph{Verification and Repair.}
Refinement methods such as Self-Refine~\citep{madaan2023selfrefine}, Reflexion~\citep{shinn2023reflexion}, Self-Debugging~\citep{chen2024selfdebug}, and CRITIC~\citep{gou2024critic} revise programs from self-feedback or external tool outputs, while process verification~\citep{lightman2024letsverify} and majority voting~\citep{wang2023selfconsistency} score or aggregate traces. In optimization modeling, recent work checks equivalence against reference models~\citep{zhai2025equivamap}, applies post-hoc dual-side, simplification-based, or semantic-anchor verification to completed models~\citep{liu2026optverifier,rahman2026verisimpl,zhang2026sacopt}, or studies iterative infeasibility diagnosis with classical IIS methods~\citep{gleeson1990identifying,chinneck2007feasibility,chen2024diagnosing,ao2026orloopbench}. However, these methods either inspect complete scripts after assembly, focus on infeasibility repair, or require reference formulations. \orkernel{} instead runs exact algebraic checks during incremental construction via a live push/pop stack, pairing block-level cut, ray, and causal IIS witnesses with gated terminal checks for silent defects.

\section{OR-Kernel}
\label{sec:method}

\begin{figure*}[t]
\centering
\includegraphics[width=\textwidth]{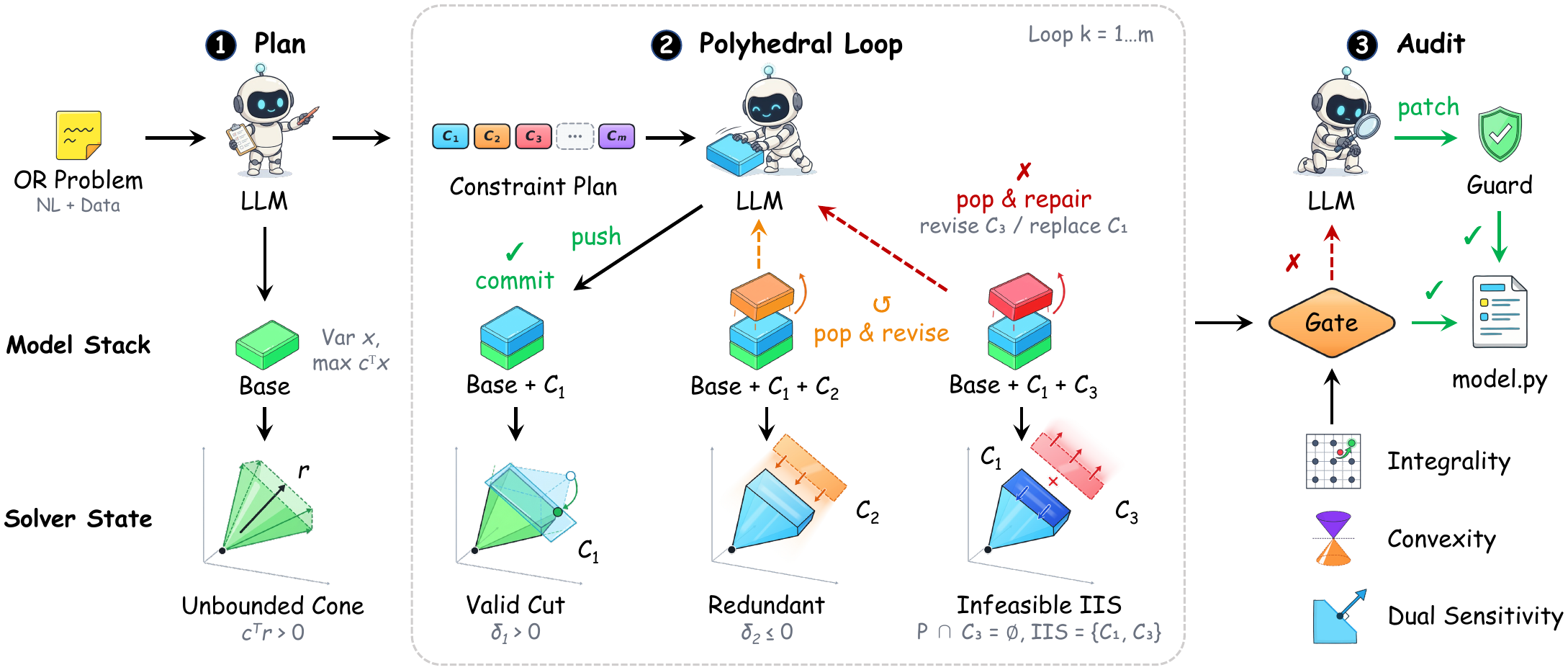}
\vskip -0.06in
\caption{Overview of \orkernel{}, coupling a frozen LLM (top), a stateful model stack (middle), and live solver state (bottom): (1)~Plan writes the constraint plan and base skeleton; (2)~Polyhedral Loop pushes blocks in order, committing valid cuts and popping redundant or conflicting blocks to repair; (3)~Audit checks integrality, convexity, and dual sensitivity behind a gate and no-regression guard.}
\label{fig:framework}
\vskip -0.1in
\end{figure*}

Given problem text $Q$ and optional structured data $D$, we generate an executable model $M$. Without loss of generality, we maximize $f(x)$ over mixed-integer variables $x = (x_C, x_I) \in \mathbb{R}^{n_c} \times \mathbb{Z}^{n_i}$, with linear objective $f(x) = c^\top x$. Instead of one-pass generation, \orkernel{} builds a stateful model stack $S_k = [C_0, C_1, \dots, C_k]$ from a base skeleton $C_0$ (Base in \cref{fig:framework}) and constraint blocks $C_1, \dots, C_k$. A frozen LLM $\mathcal{L}$ proposes blocks while a live solver runs $S_k$ to track its feasible set $\mathcal{F}_k$. \cref{fig:framework} and \cref{alg:orkernel} outline the three stages; proofs appear in \cref{app:proofs}.

\subsection{Plan and Base Skeleton}
\label{sec:method_plan}

\paragraph{Problem Decomposition.}
In Stage~1, $\mathcal{L}_{\mathrm{plan}}(Q, D)$ extracts parameters, variable domains, and objective sense, and outputs an ordered constraint plan $(p_1, \dots, p_m)$ ($m \le m_{\max}$). Each item $p_k$ groups related constraints by mathematical role rather than isolating individual inequalities, while simple bounds stay in the variable declarations. Capacity, demand, and balance constraints precede linking or logical constraints to bound open directions early.

\paragraph{Base Skeleton.}
In the same call, $\mathcal{L}_{\mathrm{plan}}(Q, D)$ generates the base skeleton $C_0$, which loads parameters, declares primary variables with types and simple bounds, and sets the objective while deferring $(p_1, \dots, p_m)$ to Stage~2. When data $D$ is given, the kernel tracks which keys are read during execution. At this stage, $C_0$ typically defines an open cone with an improving ray $r$ ($c^\top r > 0$, \cref{fig:framework}). Before setting $S \leftarrow [C_0]$, the kernel runs $C_0$ to check syntax and variables, retrying $\mathcal{L}_{\mathrm{plan}}$ up to $R$ times on failure.

\subsection{Incremental Polyhedral Construction}
\label{sec:method_loop}

\begin{algorithm}[t]
\caption{Incremental Polyhedral Diagnostics}
\label{alg:orkernel}
\begin{footnotesize}
\raggedright
\begin{algorithmic}[1]
  \REQUIRE Problem $Q$, data $D$, frozen LLM $\mathcal{L}$, retry cap $R$, audit rounds $T$, cut tolerance $\tau$, IIS cap $L_{\max}$.
  \ENSURE Executable optimization model $M$.
  \item[{\makebox[\labelwidth][l]{\textbf{Begin}}}]~
  \algstage{Stage 1: Plan and Base Skeleton}
  \STATE Plan $(p_1, \dots, p_m)$ and base $C_0 \leftarrow \mathcal{L}_{\mathrm{plan}}(Q, D)$
  \STATE Initialize stateful model stack $S \leftarrow [C_0]$
  \algstage{Stage 2: Incremental Polyhedral Construction}
  \FOR{$k = 1, \dots, m$}
    \STATE Generate constraint block $C_k \leftarrow \mathcal{L}_{\mathrm{step}}(Q, D, S, p_k)$
    \FOR{$a = 0, \dots, R$}
      \STATE Push $C_k$ onto $S$; run checks $(s, v_k, \delta_k, r_k, \mathcal{I}_k)$
      \IF{executable, feasible, \AND ($v_k > \tau$ \OR structural)}
        \STATE Commit $C_k$ to $S$ and \textbf{break} \COMMENT{valid cut}
      \ELSE
        \STATE Pop $C_k$; query $\mathcal{L}_{\mathrm{revise}}(Q, S, C_k, \delta_k, r_k, \mathcal{I}_k)$
        \STATE Revise $C_k$, replace prior block $C_j$ ($j \in \mathcal{I}_k$) and replay $S$, or certify infeasibility ($|\mathcal{I}_k| \le L_{\max}$)
      \ENDIF
    \ENDFOR
  \ENDFOR
  \algstage{Stage 3: Event-Driven Terminal Audit}
  \STATE Solve $S$ for status $s$, alerts $\mathcal{A}$, and dual report $\mathcal{D}$
  \IF{$s = \textsc{Optimal}$ \AND $\mathcal{A} = \emptyset$}
    \STATE \textbf{return} $\mathrm{Export}(S)$ \COMMENT{clean exit, zero extra calls}
  \ENDIF
  \FOR{$t = 1, \dots, T$}
    \STATE Query $\mathcal{L}_{\mathrm{audit}}(Q, S, \mathcal{A}, \mathcal{D})$ to accept or patch $\tilde{S}$
    \IF{accepted with no hard alerts}
      \STATE \textbf{break}
    \ENDIF
    \STATE Commit $\tilde{S}$ if no-regression guard passes, else roll back
  \ENDFOR
  \STATE \textbf{return} $\mathrm{Export}(S)$
  \item[{\makebox[\labelwidth][l]{\textbf{End}}}]~
\end{algorithmic}
\end{footnotesize}
\end{algorithm}

\paragraph{Stateful Model Stack.}
In Stage~2, the kernel processes $p_1, \dots, p_m$ in order. At step $k$, $\mathcal{L}_{\mathrm{step}}$ generates a candidate block $C_k$ from $(Q, D)$, the committed stack $S_{k-1}$, item $p_k$, and the previous solver state. Block $C_k$ encodes the constraints for $p_k$ and may declare local auxiliary variables. The kernel pushes $C_k$ onto $S_{k-1}$ and runs $[C_0, \dots, C_k]$ in isolation, recording an ownership map linking each added variable, constraint, and bound change to its block. If $C_k$ raises a syntax or runtime error, or makes no changes, the kernel pops $C_k$ immediately. Otherwise, it solves $S_k$ to obtain status $s$ and its diagnostic ($\delta_k$, $r_k$, or $\mathcal{I}_k$).

\paragraph{Cut Effectiveness.}
Suppose pushing $C_k$ yields a feasible stack ($s \in \{\textsc{Optimal}, \textsc{Unbounded}\}$). When $s = \textsc{Unbounded}$, the kernel solves the LP relaxation of $S_k$ to extract an improving extreme ray $r_k$ ($c^\top r_k > 0$). When $s = \textsc{Optimal}$, it records the primal solution $x_k^*$. Next, the kernel checks whether $C_k$ restricts the feasible region. If $C_k$ adds nonlinear or general constraints, or updates variable domains or bounds, it is committed directly as a structural update. When $C_k$ adds only linear constraints, we write them in inequality form as $C_k = \{x : a_i^\top x \le b_i,\; i \in I_k\}$ by splitting equalities into two opposing inequalities. Let $\mathcal{F}_{k-1}^{\mathrm{LP}}$ be the LP relaxation of $S_{k-1}$ lifted to the variables of $S_k$. The maximum LP violation of $C_k$ over $\mathcal{F}_{k-1}^{\mathrm{LP}}$ is
\begin{equation}
\label{eq:cut_effectiveness}
\delta_k = \max_{i \in I_k} \sup_{x \in \mathcal{F}_{k-1}^{\mathrm{LP}}} (a_i^\top x - b_i),
\end{equation}
with $\delta_k = +\infty$ if any $a_i^\top x$ is unbounded above on $\mathcal{F}_{k-1}^{\mathrm{LP}}$.

\begin{restatable}[Polyhedral Redundancy Criterion]{proposition}{propcut}
\label{prop:cut_effectiveness}
For $\mathcal{F}_{k-1}^{\mathrm{LP}} \neq \emptyset$ and $\delta_k$ defined in \cref{eq:cut_effectiveness}, we have $\mathcal{F}_{k-1}^{\mathrm{LP}} \cap C_k = \mathcal{F}_{k-1}^{\mathrm{LP}}$ if and only if $\delta_k \le 0$. Moreover, $\delta_k \ge \max_{i \in I_k}(a_i^\top \hat{x} - b_i)$ for all $\hat{x} \in \mathcal{F}_{k-1}^{\mathrm{LP}}$.
\end{restatable}
By \cref{prop:cut_effectiveness}, any witness violation $v_k > \tau$ ($\tau > 0$) proves $\delta_k \ge v_k > \tau$. When a prior solution $x_{k-1}^*$ is available, the kernel checks $x_{k-1}^*$ in $O(|I_k|)$ time first; otherwise it maximizes row violations in \cref{eq:cut_effectiveness} in turn and stops at the first witness $v_k > \tau$ to commit $C_k$ (Valid Cut in \cref{fig:framework}). Only if all rows of $C_k$ satisfy $\le \tau$ ($\delta_k \le \tau$, Redundant) does it pop $C_k$ and query $\mathcal{L}_{\mathrm{revise}}$ to fix a reversed or inactive constraint, or skip $C_k$ if it is already implied.

\paragraph{Causal IIS and Repair.}
When pushing $C_k$ onto a feasible stack $S_{k-1}$ ($\mathcal{F}_{k-1} \neq \emptyset$) yields $s = \textsc{Infeasible}$ ($\mathcal{F}_k = \emptyset$), the solver extracts an irreducible inconsistent subsystem (IIS) $\mathcal{I}_k$, a minimal infeasible subset of constraints and variable bounds in $S_k$. Using the ownership map, the kernel traces each row and bound in $\mathcal{I}_k$ to its owner block $C_j$, writing $j \in \mathcal{I}_k$ when $C_j$ owns at least one element of $\mathcal{I}_k$.

\begin{restatable}[Causal IIS Localization]{proposition}{propiis}
\label{prop:causal_iis}
If $\mathcal{F}_{k-1} \neq \emptyset$ and $\mathcal{F}_k = \emptyset$, every IIS $\mathcal{I}_k$ of $S_k$ satisfies $k \in \mathcal{I}_k$, and restoring feasibility requires relaxing or removing some $C_j$ ($j \in \mathcal{I}_k$).
\end{restatable}
By \cref{prop:causal_iis}, the kernel pops $C_k$ and sends the conflicting constraints and bounds in $\mathcal{I}_k$ to $\mathcal{L}_{\mathrm{revise}}$. Using $\mathcal{I}_k$, $\mathcal{L}_{\mathrm{revise}}$ either revises $C_k$ or replaces a prior conflicting block $C_j$ ($j < k$, $j \in \mathcal{I}_k$). In the latter case, the kernel replays $[C_0, \dots, C_j', \dots, C_k]$ while leaving other blocks untouched (\cref{fig:framework}). For genuinely infeasible problems, $\mathcal{L}_{\mathrm{revise}}$ may certify infeasibility only when $|\mathcal{I}_k| \le L_{\max}$ (counting rows and bounds); larger conflict sets ($|\mathcal{I}_k| > L_{\max}$) typically reflect modeling bugs, so certification is rejected and repair is enforced. Any item $p_k$ failing to commit within $R$ retries is marked dropped and passed to Stage~3.

\begin{table*}[t]
\centering
\caption{Main comparison (Pass@1, \%) across eight benchmarks. IndOR, CompOR, and B4Opt denote IndustryOR, ComplexOR, and Bench4Opt. Best and second-best scores per column are in \textbf{bold} and \underline{underlined}; inline subscripts show changes over Zero-Shot; all inference-time methods use DeepSeek-V4.1-Flash.}
\label{tab:main_results}
\vskip 0.08in
\begin{small}
\begingroup
\setlength{\tabcolsep}{3.0pt}
\setlength{\aboverulesep}{0pt}
\setlength{\belowrulesep}{0pt}
\renewcommand{\arraystretch}{1.0}
\begin{tabularx}{\textwidth}{Xcccccccccc}
\toprule
Method & NL4Opt & MAMO-E & MAMO-C & IndOR & OptMath & CompOR & LogiOR & B4Opt & Macro & Micro \\
\midrule
\multicolumn{11}{l}{\textit{\textcolor{subhdr}{Fine-Tuned LLMs}}} \\
ORLM (8B) & 82.0 & 83.5 & 33.5 & 30.0 & 4.2 & 44.4 & 14.1 & 56.8 & 43.6 & 58.6 \\
StepORLM (8B) & 84.9 & 89.4 & 52.2 & 36.0 & 8.4 & 55.6 & 25.0 & 33.0 & 48.1 & 62.7 \\
OptMATH (32B) & 89.8 & 90.8 & 50.2 & 33.0 & 30.7 & 61.1 & 34.8 & 67.6 & 57.3 & 70.1 \\
SIRL (32B) & \textbf{95.1} & \underline{93.9} & 58.6 & 47.0 & 41.0 & 72.2 & 35.9 & 66.5 & 63.8 & 75.1 \\
\midrule
\multicolumn{11}{l}{\textit{\textcolor{subhdr}{Inference-Time Methods}}} \\
Zero-Shot & 89.4 & 91.7 & \underline{72.4} & 69.0 & 45.8 & 88.9 & 68.5 & 78.4 & 75.5 & 80.2 \\
Self-Debugging & 89.4\bizero & 92.8\biup{1.1} & \underline{72.4}\bizero & 73.0\biup{4.0} & 56.0\biup{10.2} & 88.9\bizero & 73.9\biup{5.4} & \underline{80.1}\biup{1.7} & \underline{78.3}\biup{2.8} & \underline{82.4}\biup{2.2} \\
Chain-of-Experts & 85.7\bidn{3.7} & 87.7\bidn{4.0} & \underline{72.4}\bizero & 70.0\biup{1.0} & 48.8\biup{3.0} & \textbf{94.4}\biup{5.6} & 67.4\bidn{1.1} & 77.3\bidn{1.1} & 75.5\bizero & 78.3\bidn{1.9} \\
OptiMUS-0.3 & 89.4\bizero & 90.2\bidn{1.6} & 69.0\bidn{3.4} & \underline{74.0}\biup{5.0} & 51.8\biup{6.0} & 88.9\bizero & 64.1\bidn{4.3} & 79.5\biup{1.1} & 75.9\biup{0.4} & 80.0\bidn{0.2} \\
OptiTree & 84.5\bidn{4.9} & 92.8\biup{1.1} & 59.1\bidn{13.3} & \textbf{77.0}\biup{8.0} & \underline{58.4}\biup{12.7} & \textbf{94.4}\biup{5.6} & \underline{75.0}\biup{6.5} & \textbf{80.7}\biup{2.3} & 77.7\biup{2.2} & 80.7\biup{0.5} \\
\rowcolor{orkernelbg}
\textbf{\orkernel{}} (Ours) & \underline{93.9}\iup{4.5} & \textbf{94.1}\iup{2.3} & \textbf{81.8}\iup{9.4} & \textbf{77.0}\iup{8.0} & \textbf{59.6}\iup{13.9} & \textbf{94.4}\iup{5.6} & \textbf{76.1}\iup{7.6} & \underline{80.1}\iup{1.7} & \textbf{82.1}\igain{6.6} & \textbf{85.5}\igain{5.3} \\
\bottomrule
\end{tabularx}
\endgroup
\end{small}
\end{table*}

\subsection{Event-Driven Terminal Audit}
\label{sec:method_audit}

\paragraph{Integrality Check.}
In Stage~3, the kernel solves the assembled stack $S$ to obtain terminal status $s$ and solution $\hat{x}$ with objective $z_{\mathrm{MIP}} = f(\hat{x})$. Let $\mathcal{F}_{\mathrm{rel}}$ denote the continuous relaxation of $S$, and let $\mathcal{F} = \{x \in \mathcal{F}_{\mathrm{rel}} : x_I \in \mathbb{Z}^{n_i}\}$ denote the exact mixed-integer feasible set with optimum $z^* = \sup_{x \in \mathcal{F}} f(x)$. Under integer tolerance $\epsilon_{\mathrm{int}} \in (0, 1/2)$, solvers optimize over $\mathcal{F}_{\epsilon_{\mathrm{int}}} = \{x \in \mathcal{F}_{\mathrm{rel}} : \lVert x_I - \mathrm{round}(x_I) \rVert_\infty \le \epsilon_{\mathrm{int}}\}$. In a Big-$M$ constraint $g(x_C) \le M y$ ($y \in \{0, 1\}$), a residual $\hat{y} = \epsilon_{\mathrm{int}}$ relaxes $g(x_C) \le 0$ by $M \epsilon_{\mathrm{int}}$, silently deactivating the constraint when $M$ is large without solver errors.

To detect this bleed, the kernel sets $\tilde{x}_I = \mathrm{round}(\hat{x}_I)$ and solves the continuous subproblem:
\begin{equation}
\label{eq:int_rounding}
z_{\mathrm{int}} = \sup_{x \in \mathcal{F}_{\mathrm{rel}}} \{ f(x) : x_I = \tilde{x}_I \},
\end{equation}
with $z_{\mathrm{int}} = -\infty$ if \cref{eq:int_rounding} is infeasible.

\begin{restatable}[Integer-Rounding Soundness]{proposition}{propround}
\label{prop:int_rounding}
For any $\hat{x} \in \mathcal{F}_{\epsilon_{\mathrm{int}}}$ and $\tilde{x}_I = \mathrm{round}(\hat{x}_I)$, \cref{eq:int_rounding} yields $z_{\mathrm{int}} \le z^*$; if $\hat{x}$ maximizes $f$ over $\mathcal{F}_{\epsilon_{\mathrm{int}}}$ with $\hat{x}_I \in \mathbb{Z}^{n_i}$, then ${z_{\mathrm{int}} = z^* = z_{\mathrm{MIP}}}$.
\end{restatable}
By \cref{prop:int_rounding}, if $z_{\mathrm{int}} = -\infty$ or $|z_{\mathrm{int}} - z_{\mathrm{MIP}}|$ exceeds numerical tolerance, $\hat{x}$ violates exact integrality ($\hat{x}_I \notin \mathbb{Z}^{n_i}$) and triggers a hard bleed alert. To catch discrete variables declared as continuous, the kernel also checks fractional continuous variables at $\hat{x}$; if restricting them to integers changes the objective, it raises a soft integrality alert.

\paragraph{Convexity and Dual Sensitivity.}
In quadratic models, a second-order cone $\lVert y \rVert_2 \le t$ is often written as $\sum_j w_j y_j^2 \le w_0 t^2$ ($w_j, w_0 > 0$). Omitting $t \ge 0$ turns this convex Lorentz cone into a non-convex double cone. The kernel flags quadratic constraints with diagonal signature $(+, \dots, +, -)$ whose negative-term variable $t$ allows negative values. If adding $t \ge 0$ restores convex optimality and alters the status or objective, it raises a hard convexity alert. The kernel also checks for dropped Stage~2 items, empty objectives, excessive primal residuals, solver timeouts, unread keys in $D$, and Stage~2 infeasibility certifications. On optimal models, it extracts a dual sensitivity report $\mathcal{D}$ from the LP or fixed-MIP continuous problem, listing binding constraints with shadow prices $\pi_i^* = \partial z^* / \partial b_i$ and first-order coefficient sensitivities $-\pi_i^* \hat{x}_j$ with respect to $a_{ij}$.

\paragraph{Event-Driven Gate and Guard.}
Triggered checks form an alert set $\mathcal{A} = \mathcal{A}_{\mathrm{hard}} \cup \mathcal{A}_{\mathrm{soft}}$, separating hard defects (bleed, non-convex cones, dropped items, primal violations, or non-optimal status) from soft checks (integrality sensitivity, unread data, or certified infeasibility). When $s = \textsc{Optimal}$ and $\mathcal{A} = \emptyset$, the event-driven gate (Gate in \cref{fig:framework}) skips $\mathcal{L}_{\mathrm{audit}}$ and returns $\mathrm{Export}(S)$ with zero extra calls. Otherwise, for up to $T$ rounds, $\mathcal{L}_{\mathrm{audit}}(Q, S, \mathcal{A}, \mathcal{D})$ either accepts $S$ (when $\mathcal{A}_{\mathrm{hard}} = \emptyset$) or proposes a patched stack $\tilde{S}$. A no-regression guard (Guard in \cref{fig:framework}) rejects any patch that crashes, degrades an optimal model, or worsens a timeout gap. $\mathrm{Export}(S)$ writes a standalone script.

\section{Experiments}
\label{sec:experiments}

\subsection{Experimental Setup}
\label{sec:exp_setup}

\begin{table*}[t]
\centering
\caption{Cross-backbone generalization (Pass@1, \%) across five LLMs. Subscripts show changes over each base model.}
\label{tab:cross_backbone}
\vskip 0.08in
\begin{small}
\begingroup
\setlength{\tabcolsep}{3.0pt}
\setlength{\aboverulesep}{0pt}
\setlength{\belowrulesep}{0pt}
\renewcommand{\arraystretch}{1.0}
\begin{tabularx}{\textwidth}{Xcccccccccc}
\toprule
Model / Method & NL4Opt & MAMO-E & MAMO-C & IndOR & OptMath & CompOR & LogiOR & B4Opt & Macro & Micro \\
\midrule
\multicolumn{11}{l}{\textit{\textcolor{subhdr}{Open-Weight LLMs}}} \\
Qwen3.5-9B & 76.3 & 75.1 & 21.2 & 43.0 & 15.7 & 61.1 & 39.1 & 52.8 & 48.0 & 56.1 \\
\rowcolor{orkernelbg}
\quad + \orkernel{} & 89.4\iup{13.1} & 89.7\iup{14.6} & 47.8\iup{26.6} & 54.0\iup{11.0} & 31.3\iup{15.7} & 83.3\iup{22.2} & 54.3\iup{15.2} & 61.4\iup{8.5} & \textbf{63.9}\igain{15.9} & \textbf{71.3}\igain{15.2} \\
Qwen4-35B-A3B & 86.5 & 92.1 & 62.6 & 65.0 & 36.7 & 72.2 & 56.5 & 68.2 & 67.5 & 75.6 \\
\rowcolor{orkernelbg}
\quad + \orkernel{} & 92.2\iup{5.7} & 94.1\iup{2.0} & 81.8\iup{19.2} & 71.0\iup{6.0} & 62.7\iup{25.9} & 88.9\iup{16.7} & 66.3\iup{9.8} & 81.8\iup{13.6} & \textbf{79.8}\igain{12.4} & \textbf{84.8}\igain{9.2} \\
\midrule
\multicolumn{11}{l}{\textit{\textcolor{subhdr}{Frontier LLMs}}} \\
GLM-5.3-Flash & 82.4 & 90.7 & 62.1 & 62.0 & 41.0 & 66.7 & 66.3 & 73.3 & 68.1 & 75.6 \\
\rowcolor{orkernelbg}
\quad + \orkernel{} & 91.8\iup{9.4} & 93.3\iup{2.6} & 78.8\iup{16.7} & 63.0\iup{1.0} & 64.5\iup{23.5} & 88.9\iup{22.2} & 77.2\iup{10.9} & 79.5\iup{6.2} & \textbf{79.6}\igain{11.6} & \textbf{84.1}\igain{8.5} \\
Claude-Sonnet-5.5 & 79.2 & 93.0 & 58.6 & 62.0 & 48.2 & 83.3 & 58.7 & 70.5 & 69.2 & 75.8 \\
\rowcolor{orkernelbg}
\quad + \orkernel{} & 91.4\iup{12.2} & 94.7\iup{1.7} & 69.5\iup{10.8} & 61.0\idn{1.0} & 60.8\iup{12.7} & 94.4\iup{11.1} & 62.0\iup{3.3} & 74.4\iup{4.0} & \textbf{76.0}\igain{6.8} & \textbf{81.6}\igain{5.8} \\
GPT-6.1-Sol & 91.0 & 93.3 & 72.4 & 74.0 & 38.6 & 83.3 & 70.7 & 75.6 & 74.9 & 80.4 \\
\rowcolor{orkernelbg}
\quad + \orkernel{} & 93.9\iup{2.9} & 94.2\iup{0.9} & 79.8\iup{7.4} & 73.0\idn{1.0} & 57.8\iup{19.3} & 94.4\iup{11.1} & 73.9\iup{3.3} & 79.5\iup{4.0} & \textbf{80.8}\igain{6.0} & \textbf{84.7}\igain{4.3} \\
\bottomrule
\end{tabularx}
\endgroup
\end{small}
\end{table*}

\paragraph{Benchmarks and Metrics.}
We evaluate on eight public benchmarks totaling 1,642 instances: NL4Opt~\citep{ramamonjison2023nl4opt}, MAMO-E and MAMO-C~\citep{huang2024mamo}, IndustryOR~\citep{huang2024orlm}, OptMath~\citep{lu2025optmath}, ComplexOR~\citep{xiao2024chain}, LogiOR~\citep{yang2025logior}, and Bench4Opt~\citep{wang2025bench4opt}. We use cleaned splits (following \citet{chen2025sirl} where available) with five reference objective fixes (\cref{app:benchmarks}), spanning LP, MILP, QP, SOCP, and NLP problems, including infeasible instances and external data $D$. Each program runs in isolation under a $60\,\mathrm{s}$ time limit. A feasible problem passes (Pass@1; \citealp{chen2021codex}) if its optimal objective matches the reference within $10^{-5}$ relative or $10^{-6}$ absolute tolerance, and an infeasible one passes when certified infeasible. We report unweighted benchmark mean (Macro), instance accuracy (Micro), and output tokens relative to Zero-Shot.

\paragraph{Baselines.}
We compare \orkernel{} against four fine-tuned models: ORLM~(8B)~\citep{huang2024orlm}, StepORLM~(8B)~\citep{steporlm2025}, OptMATH~(32B)~\citep{lu2025optmath}, and SIRL~(32B)~\citep{chen2025sirl}; and five training-free methods on the same base LLM: Zero-Shot, Self-Debugging~\citep{chen2024selfdebug} (up to four full-script repair rounds using tracebacks, solver status, and Gurobi IIS), Chain-of-Experts~\citep{xiao2024chain}, OptiMUS-0.3~\citep{ahmaditeshnizi2024optimus}, and OptiTree~\citep{liu2025optitree}. For test-time scaling, we also compare with majority voting (Self-Consistency; \citealp{wang2023selfconsistency}).

\paragraph{Implementation Details.}
We use DeepSeek-V4.1-Flash-1017 as the primary backbone, alongside two open-weight and three frontier LLMs (\cref{tab:cross_backbone}). Models decode at temperature $0.6$ by default. Inference-time methods generate Gurobi~14.0.0 Python code, while fine-tuned baselines use their official prompts and native solvers (Gurobi or COPT~8.0.3). Local models run on one A100 GPU. \orkernel{} uses fixed settings across all tasks and models ($m_{\max} = 10$, $R = 2$, $T = 2$, $\tau = 10^{-6}$, $L_{\max} = 6$); details and prompts appear in \cref{app:hyperparams,app:prompts}.

\subsection{Main Results}
\label{sec:exp_main}

\begin{figure}[t]
\centering
\includegraphics[width=0.86\columnwidth]{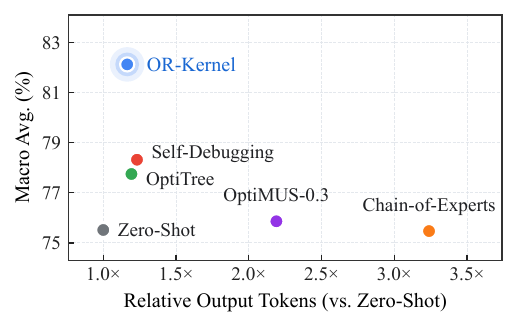}
\vskip -0.08in
\caption{Accuracy--cost trade-off across eight benchmarks. Macro Pass@1 versus relative output tokens.}
\label{fig:pareto}
\vskip -0.1in
\end{figure}

\paragraph{Overall Performance.}
\orkernel{} achieves $82.1\%$ Macro and $85.5\%$ Micro Pass@1 across the eight benchmarks, up $6.6$ and $5.3$ points over Zero-Shot at $1.16\times$ tokens (\cref{tab:main_results,fig:pareto}). Gains are largest on multi-constraint benchmarks such as OptMath ($+13.9$) and MAMO-C ($+9.4$), and hold across nine seeds (\cref{tab:appendix_9seed}: $82.2 \pm 0.6\%$ vs.\ $79.3 \pm 0.7\%$ for Self-Debugging and $76.6 \pm 0.9\%$ for Zero-Shot). Among fine-tuned models, SIRL~(32B) leads on NL4Opt ($95.1\%$) but drops sharply on harder benchmarks like IndustryOR ($47.0\%$) and LogiOR ($35.9\%$), averaging $63.8\%$ Macro accuracy. Among inference-time baselines, multi-agent and tree-search pipelines spend $1.19\times$ to $3.24\times$ tokens yet add at most $2.2$ Macro points; unverified handoffs and mismatched templates frequently corrupt valid constraints (e.g., Chain-of-Experts drops Micro to $78.3\%$, and OptiTree falls to $59.1\%$ on MAMO-C). Self-Debugging reaches $78.3\%$ Macro at $1.23\times$ tokens but stops at any finite optimum and misses silent errors. \orkernel{} beats Self-Debugging by $3.8$ Macro and $3.1$ Micro points while using fewer output tokens.

\paragraph{Cross-Backbone Generalization.}
With prompts and hyperparameters fixed, \orkernel{} improves all five additional backbones in \cref{tab:cross_backbone} and raises Macro accuracy by $6.0$ to $15.9$ points and Micro accuracy by $4.3$ to $15.2$ points. Open-weight models gain most: Qwen3.5-9B rises from $48.0\%$ to $63.9\%$ Macro accuracy ($+15.9$), matching fine-tuned SIRL~(32B) ($63.8\%$) without training, while Qwen4-35B-A3B reaches $79.8\%$ Macro and $84.8\%$ Micro accuracy ($+12.4$ and $+9.2$), ahead of every tested frontier LLM in zero-shot mode. Frontier models also gain $+6.0$ to $+11.6$ Macro points, up to $80.8\%$ on GPT-6.1-Sol. Accuracy improves on 38 of 40 model-benchmark pairs, led by OptMath ($+12.7$ to $+25.9$) and MAMO-C ($+7.4$ to $+26.6$).

\subsection{Ablation Studies}
\label{sec:exp_ablation}

\paragraph{Component Ablation.}
\cref{tab:ablation} removes one component at a time across all eight benchmarks. Replacing incremental construction with a single-pass draft (w/o Incremental Construction) drops Macro accuracy to $81.0\%$ and increases tokens to $1.24\times$, as more compound errors reach Stage~3. Disabling step checks and rollbacks (w/o Step Diagnostics) lowers Macro accuracy to $80.8\%$; decomposition alone helps little without live solver checks. Removing Stage~3 (w/o Terminal Audit) causes the largest drop ($-2.7$ points to $79.4\%$ Macro and $83.3\%$ Micro), because silent defects like Big-$M$ bleed and non-convex cones remain feasible in Stage~2. Running the auditor on every instance (w/o Event-Driven Gate) raises tokens to $1.38\times$ for only $+0.2$ points ($82.3\%$), so the gate saves calls with minimal loss.

\begin{table}[t]
\centering
\caption{Ablation study of \orkernel{} across eight benchmarks. Each row removes one component from the full system.}
\label{tab:ablation}
\vskip 0.08in
\begin{small}
\begingroup
\setlength{\tabcolsep}{5.5pt}
\setlength{\aboverulesep}{0pt}
\setlength{\belowrulesep}{0pt}
\renewcommand{\arraystretch}{1.0}
\begin{tabularx}{\columnwidth}{Xccc}
\toprule
Variant & Macro & Micro & Tokens \\
\midrule
\rowcolor{orkernelbg}
\textbf{\orkernel{}} & 82.1 & 85.5 & 1.16$\times$ \\
\midrule
\quad w/o Incremental Construction & 81.0 & 84.1 & 1.24$\times$ \\
\quad w/o Step Diagnostics & 80.8 & 84.8 & 1.14$\times$ \\
\quad w/o Terminal Audit & 79.4 & 83.3 & 1.03$\times$ \\
\quad w/o Event-Driven Gate & 82.3 & 85.6 & 1.38$\times$ \\
\bottomrule
\end{tabularx}
\endgroup
\end{small}
\vskip -0.1in
\end{table}

\begin{table}[t]
\centering
\caption{Controlled design ablations on the four hard benchmarks (default $2.58$ blocks). Mean block counts appear in parentheses for granularity variants; Calls is mean LLM calls per instance.}
\label{tab:design_choices}
\vskip 0.08in
\begin{small}
\begingroup
\setlength{\tabcolsep}{3.5pt}
\setlength{\aboverulesep}{0pt}
\setlength{\belowrulesep}{0pt}
\renewcommand{\arraystretch}{1.0}
\begin{tabularx}{\columnwidth}{l*{4}{>{\centering\arraybackslash}X}}
\toprule
Setting & Macro & Micro & Calls & Tokens \\
\midrule
\rowcolor{orkernelbg}
\textbf{\orkernel{}} & \textbf{73.6} & \textbf{73.4} & 4.04 & 1.23$\times$ \\
\midrule
\multicolumn{5}{l}{\textit{\textcolor{subhdr}{Feedback Signal}}} \\
Plain Status Only & 70.6 & 69.9 & 3.77 & 1.19$\times$ \\
Raw Solver Logs & 70.4 & 69.5 & 3.82 & 1.16$\times$ \\
LLM Self-Critic & 71.2 & 70.2 & 7.65 & 2.15$\times$ \\
\midrule
\multicolumn{5}{l}{\textit{\textcolor{subhdr}{Constraint Ordering}}} \\
Random Order & 73.2 & 73.3 & 4.11 & 1.30$\times$ \\
Reverse Order & 73.1 & 72.9 & 4.13 & 1.32$\times$ \\
\midrule
\multicolumn{5}{l}{\textit{\textcolor{subhdr}{Block Granularity}}} \\
Single Block (1.00) & 72.9 & 72.9 & 2.34 & 1.12$\times$ \\
Fine-Grained (8.21) & 73.4 & \textbf{73.4} & 12.87 & 2.43$\times$ \\
\bottomrule
\end{tabularx}
\endgroup
\end{small}
\vskip -0.1in
\end{table}

\paragraph{Feedback Signals.}
\cref{tab:design_choices} varies feedback on the four hard benchmarks where Zero-Shot is below $75\%$ (MAMO-C, IndustryOR, OptMath, and LogiOR), holding the Stage~1 plan, $C_0$, and budgets ($R = 2, T = 2$) fixed. Full algebraic diagnostics reach $73.6\%$ Macro and $73.4\%$ Micro accuracy at $1.23\times$ tokens. Plain status codes and tracebacks (Plain Status Only) drop Macro accuracy by $3.0$ points to $70.6\%$, and adding objective values with unattributed IIS names (Raw Solver Logs) yields $70.4\%$: raw logs help little without block attribution and polyhedral witnesses. Replacing solver feedback with LLM self-review (LLM Self-Critic) nearly doubles calls ($7.65$ vs.\ $4.04$) and tokens ($2.15\times$) but scores only $71.2\%$ ($-2.4$), indicating that gains come from solver feedback rather than extra turns.

\paragraph{Ordering and Block Granularity.}
\cref{tab:design_choices} also tests constraint ordering and block granularity. Random Order ($73.2\%$) and Reverse Order ($73.1\%$) stay within $0.5$ Macro points of default ($73.6\%$), while the default ordering bounds open rays early and saves repair tokens ($1.23\times$ vs.\ $1.30\times$ and $1.32\times$). Merging constraints into a Single Block ($1.00$ block) loses isolation and drops Macro accuracy to $72.9\%$ ($-0.7$). Splitting into single-constraint blocks (Fine-Grained, $8.21$ blocks) matches default Micro accuracy ($73.4\%$) but more than triples calls ($12.87$ vs.\ $4.04$) and nearly doubles tokens ($2.43\times$). Grouping related constraints ($2.58$ blocks) preserves isolation without extra calls.

\subsection{Efficiency and Test-Time Scaling}
\label{sec:exp_scaling}

\begin{table}[t]
\centering
\caption{Stage-wise overhead across eight benchmarks. Active is the share invoking LLM calls; Solver is mean Gurobi time.}
\label{tab:overhead}
\vskip 0.08in
\begin{small}
\begingroup
\setlength{\tabcolsep}{3.8pt}
\renewcommand{\arraystretch}{1.0}
\begin{tabularx}{\columnwidth}{Xcccc}
\toprule
Stage & Active (\%) & Calls & Tokens & Solver (ms) \\
\midrule
Plan \& Skeleton & 100.0 & 1.02 & 0.74$\times$ & 14.8 \\
Block Synthesis & 100.0 & 2.16 & 0.20$\times$ & 110.9 \\
Diagnostic Repair & 10.7 & 0.14 & 0.09$\times$ & 17.4 \\
Terminal Audit & 16.1 & 0.19 & 0.13$\times$ & 43.3 \\
\midrule
\textbf{Total} & -- & \textbf{3.50} & \textbf{1.16$\times$} & \textbf{186.5} \\
\bottomrule
\end{tabularx}
\endgroup
\end{small}
\vskip -0.1in
\end{table}

\paragraph{Stage-Wise Overhead.}
\cref{tab:overhead} breaks down cost by stage, averaged across all benchmarks. Plan \& Skeleton runs on every problem, averaging $1.02$ calls and $0.74\times$ output tokens. Although Block Synthesis averages $2.16$ calls per problem, it adds only $0.20\times$ output tokens because each step writes a short constraint block rather than a full script. Repair stays sparse: Diagnostic Repair triggers on $10.7\%$ of problems ($0.09\times$) and Terminal Audit on $16.1\%$ ($0.13\times$), skipping Stage~3 calls on $83.9\%$. In total, \orkernel{} averages $3.50$ calls, $1.16\times$ output tokens, and $186.5\,\mathrm{ms}$ of Gurobi time per problem, far below LLM decoding time.

\begin{figure}[t]
\centering
\includegraphics[width=\columnwidth]{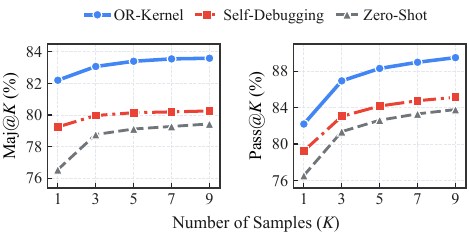}
\vskip -0.08in
\caption{Test-time scaling across eight benchmarks. Macro Maj@$K$ (left) and Pass@$K$ (right) over $\binom{9}{K}$ subsets of nine runs.}
\label{fig:scaling}
\vskip -0.12in
\end{figure}

\paragraph{Test-Time Scaling.}
\cref{fig:scaling} evaluates scaling for $K \in \{1, 3, 5, 7, 9\}$ over all $\binom{9}{K}$ subsets of nine runs under majority voting (Maj@$K$) and Pass@$K$ (\cref{app:scaling_results}). In Macro Maj@$K$, Zero-Shot voting (Self-Consistency) levels off at $79.4\%$ at $K = 9$ (from $76.6\%$ at $K = 1$), while Self-Debugging rises from $79.3\%$ to $80.3\%$ as silent errors dominate. Even at $K = 1$, \orkernel{} ($82.2\%$) beats nine-sample majority voting of both baselines, reaching $83.6\%$ Macro Maj@9 ($86.6\%$ Micro). Under Pass@$K$, \orkernel{} scales from $82.2\%$ to $89.5\%$ Macro ($91.7\%$ Micro) at $K = 9$, ahead of Self-Debugging ($85.1\%$) and Zero-Shot ($83.8\%$) by $4.4$ and $5.7$ points. Incremental solver checks therefore recover valid formulations that repeated baseline sampling misses.

\subsection{Error Analysis and Case Study}
\label{sec:exp_analysis}

\begin{figure}[t]
\centering
\includegraphics[width=\columnwidth]{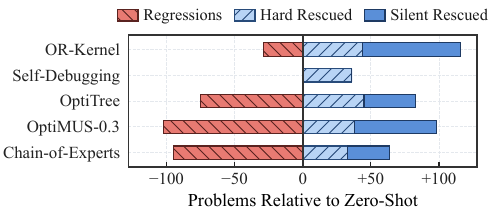}
\vskip -0.08in
\caption{Error rescue relative to Zero-Shot. \orkernel{} fixes both failure types (right) with low regressions (left).}
\label{fig:error_conversion}
\vskip -0.10in
\end{figure}

\paragraph{Error Rescue and Regressions.}
We group outcomes across all benchmarks relative to Zero-Shot (\cref{fig:error_conversion}). Among the $325$ Zero-Shot failures, $93$ are hard failures (syntax, runtime, or non-optimal status) and $232$ ($71.4\%$) are silent objective errors that return a wrong finite optimum. Self-Debugging fixes $36$ hard failures with zero regressions, but fixes $0$ of the $232$ silent failures because it triggers only on crashes or non-optimal status. Multi-agent and tree-search baselines fix $31$ to $60$ silent failures, but add $75$ to $102$ regressions on Zero-Shot passes, giving a net change of $-31$ to $+8$ instances. \orkernel{} fixes $44$ hard and $72$ silent failures with $29$ regressions ($+87$ net). Hard failures drop from $93$ to $12$, with zero crashes. In \cref{tab:problem_types} (\cref{app:benchmarks}), \orkernel{} gets the best Pass@1 on ILP ($90.8\%$), MILP ($61.6\%$), and NLP ($90.4\%$), and ties for first on Infeasible ($78.9\%$). Multi-agent and tree-search baselines drop on MILP and infeasible problems, while SIRL drops to $28.8\%$ on NLP.

\begin{table}[t]
\centering
\caption{Pass@1 (\%) by problem class across 1,642 instances (NLP includes QP/SOCP; best in \textbf{bold}, second \underline{underlined}).}
\label{tab:problem_types}
\vskip 0.08in
\begin{small}
\begingroup
\setlength{\tabcolsep}{3.0pt}
\setlength{\aboverulesep}{0pt}
\setlength{\belowrulesep}{0pt}
\renewcommand{\arraystretch}{1.0}
\begin{tabularx}{\columnwidth}{l*{5}{>{\centering\arraybackslash}X}}
\toprule
Method & LP & ILP & MILP & NLP & Infeas. \\
\midrule
SIRL (32B) & 59.8 & \underline{87.6} & 39.0 & 28.8 & \textbf{78.9} \\
\midrule
Zero-Shot & 77.3 & 85.5 & \underline{60.5} & 53.8 & \textbf{78.9} \\
Self-Debugging & 78.8 & 87.1 & \underline{60.5} & \underline{80.8} & \textbf{78.9} \\
Chain-of-Experts & 78.2 & 83.5 & 57.0 & 57.7 & 36.8 \\
OptiMUS-0.3 & 77.6 & 86.1 & 51.7 & 71.2 & 52.6 \\
OptiTree & \textbf{80.4} & 86.4 & 46.5 & \underline{80.8} & 73.7 \\
\rowcolor{orkernelbg}
\textbf{\orkernel{}} & \underline{80.1} & \textbf{90.8} & \textbf{61.6} & \textbf{90.4} & \textbf{78.9} \\
\bottomrule
\end{tabularx}
\endgroup
\end{small}
\vskip -0.08in
\end{table}

\begin{figure}[t]
\centering
\includegraphics[width=\columnwidth]{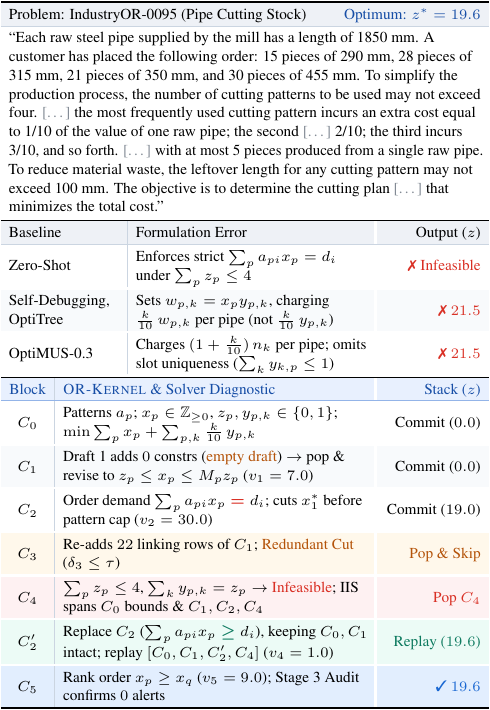}
\vskip -0.04in
\caption{Case study on IndustryOR-0095 ($z^* = 19.6$). Baselines fail via equality infeasibility or per-pipe surcharges; \orkernel{} skips $C_3$ ($\delta_3 \le \tau$) and repairs $C_2$ from the IIS.}
\label{fig:case_study}
\end{figure}

\paragraph{Case Study.}
\cref{fig:case_study} traces IndustryOR-0095, a cutting-stock problem with a four-pattern cap and rank-based surcharges ($z^* = 19.6$). Zero-Shot enforces strict demand equality ($\sum_p a_{pi} x_p = d_i$) and becomes infeasible under the pattern cap; Self-Debugging, OptiTree, and OptiMUS-0.3 charge the rank fee per pipe and return $21.5$, and Chain-of-Experts hits an API error. \orkernel{} commits base variables and costs in $C_0$, revises an empty draft of $C_1$ into linking rows, and commits demand equality in $C_2$. When $C_3$ repeats the $22$ linking rows in $C_1$, the cut check finds $\delta_3 \le \tau$ and skips it. Pushing the pattern cap $C_4$ is infeasible; the IIS spans $C_0$ bounds and rows in $C_1$, $C_2$, and $C_4$. \orkernel{} relaxes $C_2$ to inequality ($C_2'$) and replays $[C_0, C_1, C_2', C_4]$, reaching $19.6$ after $C_5$. \cref{fig:case_study_optmath} (\cref{app:case_study}) shows Stage~3 catching Big-$M$ bleed on OptMath-0062.

\section{Conclusion}
\label{sec:conclusion}

Optimal status alone is not enough to judge a generated optimization model. We presented \orkernel{}, a training-free kernel that replaces stateless script generation with incremental polyhedral construction in a live solver. Pairing a push/pop stack with algebraic solver checks, an event-driven gate, and a no-regression guard catches hard conflicts and silent defects while preserving committed blocks. Across eight benchmarks and six backbones, \orkernel{} improves Macro Pass@1 by $+6.0$ to $+15.9$ points, outperforming fine-tuned and training-free baselines at $1.16\times$ zero-shot output tokens on DeepSeek-V4.1-Flash. Many remaining errors are semantic misreadings that yield algebraically valid models; semantic checks and diagnostics for nonlinear and stochastic programs are natural next steps.

\clearpage

\section*{Impact Statement}

\paragraph{Ethical impacts.}
We believe this work raises no ethical concerns in its motivation, design, experiments, or data usage. All evaluations use public optimization benchmarks and standard solvers. \orkernel{} is intended to improve the reliability of LLM-assisted optimization modeling for research and engineering use.

\paragraph{Expected societal implications.}
\orkernel{} helps detect silent modeling errors and locate faulty constraints during formulation. It offers a practical, training-free way to make automated optimization modeling more reliable in applications such as logistics, scheduling, and resource planning. Because \orkernel{} uses a frozen base LLM and does not change model weights, its safety behavior depends on the alignment of the base model.

\section*{AI Disclosure Statement}
The authors used generative AI tools to improve the language clarity, readability, and presentation of portions of the manuscript. These tools were not used to generate research ideas, experimental results, or scientific claims. All suggested edits were reviewed, revised, and verified by the authors, who take full responsibility for the accuracy, originality, and integrity of all content in this paper.

\bibliography{references}

\begin{thebibliography}{47}
\providecommand{\natexlab}[1]{#1}
\providecommand{\url}[1]{\texttt{#1}}
\expandafter\ifx\csname urlstyle\endcsname\relax
  \providecommand{\doi}[1]{doi: #1}\else
  \providecommand{\doi}{doi: \begingroup \urlstyle{rm}\Url}\fi

\bibitem[Abdul~Rahman et~al.(2026)Abdul~Rahman, Andrade~Cuellar, Raissov, and
  Raza]{rahman2026verisimpl}
Abdul~Rahman, S., Andrade~Cuellar, S.~A., Raissov, G., and Raza, M.
\newblock {VeriSimpl}: Robust optimization modeling from natural language using
  simplification-based verification.
\newblock In \emph{International Conference on Machine Learning}, pp.\
  103091--103123. PMLR, 2026.

\bibitem[AhmadiTeshnizi et~al.(2024{\natexlab{a}})AhmadiTeshnizi, Gao,
  Brunborg, Talaei, Lawless, and Udell]{ahmaditeshnizi2024optimus}
AhmadiTeshnizi, A., Gao, W., Brunborg, H., Talaei, S., Lawless, C., and Udell,
  M.
\newblock {OptiMUS-0.3}: Using large language models to model and solve
  optimization problems at scale.
\newblock \emph{arXiv preprint arXiv:2407.19633}, 2024{\natexlab{a}}.

\bibitem[AhmadiTeshnizi et~al.(2024{\natexlab{b}})AhmadiTeshnizi, Gao, and
  Udell]{ahmaditeshnizi2024optimusicml}
AhmadiTeshnizi, A., Gao, W., and Udell, M.
\newblock {OptiMUS}: Scalable optimization modeling with {(MI)LP} solvers and
  large language models.
\newblock In \emph{International Conference on Machine Learning}, pp.\
  577--596. PMLR, 2024{\natexlab{b}}.

\bibitem[Ao et~al.(2026)Ao, Simchi-Levi, and Wang]{ao2026orloopbench}
Ao, R., Simchi-Levi, D., and Wang, X.
\newblock {ORLoopBench}: Solver-in-the-loop benchmarks for self-correction and
  behavioral rationality in operations research.
\newblock In \emph{International Conference on Machine Learning}, pp.\
  3056--3102. PMLR, 2026.

\bibitem[Astorga et~al.(2025)Astorga, Liu, Xiao, and Van
  Der~Schaar]{astorga2025autoformulation}
Astorga, N., Liu, T., Xiao, Y., and Van Der~Schaar, M.
\newblock Autoformulation of mathematical optimization models using {LLM}s.
\newblock In \emph{International Conference on Machine Learning}, pp.\
  1864--1886. PMLR, 2025.

\bibitem[Bertsimas \& Tsitsiklis(1997)Bertsimas and
  Tsitsiklis]{bertsimas1997introduction}
Bertsimas, D. and Tsitsiklis, J.~N.
\newblock \emph{Introduction to Linear Optimization}.
\newblock Athena Scientific, 1997.

\bibitem[Chen et~al.(2024{\natexlab{a}})Chen, Constante-Flores, and
  Li]{chen2024diagnosing}
Chen, H., Constante-Flores, G.~E., and Li, C.
\newblock Diagnosing infeasible optimization problems using large language
  models.
\newblock \emph{INFOR: Information Systems and Operational Research},
  62\penalty0 (4):\penalty0 573--587, 2024{\natexlab{a}}.

\bibitem[Chen et~al.(2021)Chen, Tworek, Jun, Yuan, Pinto, Kaplan, Edwards,
  Burda, Joseph, Brockman, et~al.]{chen2021codex}
Chen, M., Tworek, J., Jun, H., Yuan, Q., Pinto, H. P. D.~O., Kaplan, J.,
  Edwards, H., Burda, Y., Joseph, N., Brockman, G., et~al.
\newblock Evaluating large language models trained on code.
\newblock \emph{arXiv preprint arXiv:2107.03374}, 2021.

\bibitem[Chen et~al.(2024{\natexlab{b}})Chen, Lin, Sch{\"a}rli, and
  Zhou]{chen2024selfdebug}
Chen, X., Lin, M., Sch{\"a}rli, N., and Zhou, D.
\newblock Teaching large language models to self-debug.
\newblock In \emph{International Conference on Learning Representations}, pp.\
  8746--8825, 2024{\natexlab{b}}.

\bibitem[Chen et~al.(2025)Chen, Xia, Shao, Ge, and Ye]{chen2025sirl}
Chen, Y., Xia, J., Shao, S., Ge, D., and Ye, Y.
\newblock Solver-informed {RL}: Grounding large language models for authentic
  optimization modeling.
\newblock In \emph{Advances in Neural Information Processing Systems},
  volume~38, pp.\  106027--106069, 2025.

\bibitem[Chinneck(2008)]{chinneck2007feasibility}
Chinneck, J.~W.
\newblock \emph{Feasibility and Infeasibility in Optimization: Algorithms and
  Computational Methods}, volume 118 of \emph{International Series in
  Operations Research \& Management Science}.
\newblock Springer, 2008.

\bibitem[Ding et~al.(2026)Ding, Tan, Zhang, and Chen]{ding2026orr1}
Ding, Z., Tan, Z., Zhang, J., and Chen, T.
\newblock {OR-R1}: Automating modeling and solving of operations research
  optimization problem via test-time reinforcement learning.
\newblock In \emph{Proceedings of the AAAI Conference on Artificial
  Intelligence}, volume~40, pp.\  228--236, 2026.

\bibitem[Gleeson \& Ryan(1990)Gleeson and Ryan]{gleeson1990identifying}
Gleeson, J. and Ryan, J.
\newblock Identifying minimally infeasible subsystems of inequalities.
\newblock \emph{ORSA Journal on Computing}, 2\penalty0 (1):\penalty0 61--63,
  1990.

\bibitem[Gou et~al.(2024)Gou, Shao, Gong, Shen, Yang, Duan, and
  Chen]{gou2024critic}
Gou, Z., Shao, Z., Gong, Y., Shen, Y., Yang, Y., Duan, N., and Chen, W.
\newblock {CRITIC}: Large language models can self-correct with
  tool-interactive critiquing.
\newblock In \emph{International Conference on Learning Representations}, pp.\
  57734--57811, 2024.

\bibitem[Guo et~al.(2025)Guo, Yang, Zhang, Song, Wang, Zhu, Xu, Zhang, Ma, Bi,
  et~al.]{guo2025deepseekr1}
Guo, D., Yang, D., Zhang, H., Song, J., Wang, P., Zhu, Q., Xu, R., Zhang, R.,
  Ma, S., Bi, X., et~al.
\newblock {DeepSeek-R1} incentivizes reasoning in {LLM}s through reinforcement
  learning.
\newblock \emph{Nature}, 645\penalty0 (8081):\penalty0 633--638, 2025.

\bibitem[Huang et~al.(2025{\natexlab{a}})Huang, Tang, Hu, Jiang, Zheng, Ge,
  Wang, and Wang]{huang2024orlm}
Huang, C., Tang, Z., Hu, S., Jiang, R., Zheng, X., Ge, D., Wang, B., and Wang,
  Z.
\newblock {ORLM}: A customizable framework in training large models for
  automated optimization modeling.
\newblock \emph{Operations Research}, 73\penalty0 (6):\penalty0 2986--3009,
  2025{\natexlab{a}}.

\bibitem[Huang et~al.(2025{\natexlab{b}})Huang, Shen, Hu, Gao, and
  Wang]{huang2024mamo}
Huang, X., Shen, Q., Hu, Y., Gao, A., and Wang, B.
\newblock {LLM}s for mathematical modeling: Towards bridging the gap between
  natural and mathematical languages.
\newblock In \emph{Findings of the Association for Computational Linguistics:
  NAACL 2025}, pp.\  2678--2710, 2025{\natexlab{b}}.

\bibitem[Jiang et~al.(2025)Jiang, Shu, Qian, Lu, Zhou, Zhou, and
  Yu]{jiang2025llmopt}
Jiang, C., Shu, X., Qian, H., Lu, X., Zhou, J., Zhou, A., and Yu, Y.
\newblock {LLMOPT}: Learning to define and solve general optimization problems
  from scratch.
\newblock In \emph{International Conference on Learning Representations}, pp.\
  101580--101606, 2025.

\bibitem[Kong et~al.(2026)Kong, Qu, Guo, Ouyang, Jiang, Zheng, Ma, Zhuang,
  Tang, Li, et~al.]{kong2026alphaopt}
Kong, M., Qu, A., Guo, X., Ouyang, W., Jiang, C., Zheng, H., Ma, Y., Zhuang,
  D., Tang, Y., Li, J., et~al.
\newblock {AlphaOPT}: Formulating optimization programs with self-improving
  {LLM} experience library.
\newblock In \emph{Proceedings of the 32nd ACM SIGKDD Conference on Knowledge
  Discovery and Data Mining V. 2}, pp.\  2389--2400, 2026.

\bibitem[Li et~al.(2023)Li, Mellou, Zhang, Pathuri, and
  Menache]{li2023optiguide}
Li, B., Mellou, K., Zhang, B., Pathuri, J., and Menache, I.
\newblock Large language models for supply chain optimization.
\newblock \emph{arXiv preprint arXiv:2307.03875}, 2023.

\bibitem[Li et~al.(2025{\natexlab{a}})Li, Zhao, Yu, Liu, Cheng, Chen, Chen,
  Chen, Zhao, and Chen]{li2025solverllm}
Li, D., Zhao, X., Yu, L., Liu, Y., Cheng, W., Chen, Z., Chen, Z., Chen, F.,
  Zhao, C., and Chen, H.
\newblock {SolverLLM}: Leveraging test-time scaling for optimization problem
  via {LLM}-guided search.
\newblock In \emph{Advances in Neural Information Processing Systems},
  volume~38, pp.\  100028--100058, 2025{\natexlab{a}}.

\bibitem[Li et~al.(2025{\natexlab{b}})Li, Kulkarni, Menache, Wu, and
  Li]{li2025milpevolve}
Li, S., Kulkarni, J., Menache, I., Wu, C., and Li, B.
\newblock Towards foundation models for mixed integer linear programming.
\newblock In \emph{International Conference on Learning Representations}, pp.\
  88590--88638, 2025{\natexlab{b}}.

\bibitem[Lightman et~al.(2024)Lightman, Kosaraju, Burda, Edwards, Baker, Lee,
  Leike, Schulman, Sutskever, and Cobbe]{lightman2024letsverify}
Lightman, H., Kosaraju, V., Burda, Y., Edwards, H., Baker, B., Lee, T., Leike,
  J., Schulman, J., Sutskever, I., and Cobbe, K.
\newblock Let's verify step by step.
\newblock In \emph{International Conference on Learning Representations}, pp.\
  39578--39601, 2024.

\bibitem[Liu et~al.(2025)Liu, Wang, Cai, Han, Kuang, and Hao]{liu2025optitree}
Liu, H., Wang, J., Cai, Y., Han, X., Kuang, Y., and Hao, J.
\newblock {OptiTree}: Hierarchical thoughts generation with tree search for
  {LLM} optimization modeling.
\newblock In \emph{Advances in Neural Information Processing Systems},
  volume~38, pp.\  120713--120781, 2025.

\bibitem[Liu et~al.(2026)Liu, Wang, Niu, Han, Xu, Ye, Geng, Zhu, Zhong, Yuan,
  et~al.]{liu2026optverifier}
Liu, H., Wang, J., Niu, B., Han, X., Xu, Y., Ye, M., Geng, Z., Zhu, F., Zhong,
  T., Yuan, M., et~al.
\newblock {Opt-Verifier}: Unleashing the power of {LLM}s for optimization
  modeling via dual-side verification.
\newblock In \emph{International Conference on Machine Learning}, pp.\
  78808--78849. PMLR, 2026.

\bibitem[Lu et~al.(2025)Lu, Xie, Wu, Ren, Chen, and Wen]{lu2025optmath}
Lu, H., Xie, Z., Wu, Y., Ren, C., Chen, Y., and Wen, Z.
\newblock {OptMATH}: A scalable bidirectional data synthesis framework for
  optimization modeling.
\newblock In \emph{International Conference on Machine Learning}, pp.\
  40769--40802. PMLR, 2025.

\bibitem[Ma et~al.(2026)Ma, Gong, Guo, Chen, Ma, Cao, and Zhang]{ma2026llamoco}
Ma, Z., Gong, Y.-J., Guo, H., Chen, J., Ma, Y., Cao, Z., and Zhang, J.
\newblock {LLaMoCo}: Instruction tuning of large language models for
  optimization code generation.
\newblock \emph{IEEE Transactions on Evolutionary Computation}, 30\penalty0
  (4):\penalty0 1390--1404, 2026.

\bibitem[Madaan et~al.(2023)Madaan, Tandon, Gupta, Hallinan, Gao, Wiegreffe,
  Alon, Dziri, Prabhumoye, Yang, et~al.]{madaan2023selfrefine}
Madaan, A., Tandon, N., Gupta, P., Hallinan, S., Gao, L., Wiegreffe, S., Alon,
  U., Dziri, N., Prabhumoye, S., Yang, Y., et~al.
\newblock {Self-Refine}: Iterative refinement with self-feedback.
\newblock In \emph{Advances in Neural Information Processing Systems},
  volume~36, pp.\  46534--46594, 2023.

\bibitem[Ramamonjison et~al.(2022)Ramamonjison, Li, Yu, He, Rengan,
  Banitalebi-Dehkordi, Zhou, and Zhang]{ramamonjison2022augmenting}
Ramamonjison, R., Li, H., Yu, T., He, S., Rengan, V., Banitalebi-Dehkordi, A.,
  Zhou, Z., and Zhang, Y.
\newblock Augmenting operations research with auto-formulation of optimization
  models from problem descriptions.
\newblock In \emph{Proceedings of the 2022 Conference on Empirical Methods in
  Natural Language Processing: Industry Track}, pp.\  29--62, 2022.

\bibitem[Ramamonjison et~al.(2023)Ramamonjison, Yu, Li, Li, Carenini, Ghaddar,
  He, Mostajabdaveh, Banitalebi-Dehkordi, Zhou, et~al.]{ramamonjison2023nl4opt}
Ramamonjison, R., Yu, T., Li, R., Li, H., Carenini, G., Ghaddar, B., He, S.,
  Mostajabdaveh, M., Banitalebi-Dehkordi, A., Zhou, Z., et~al.
\newblock {NL4Opt} competition: Formulating optimization problems based on
  their natural language descriptions.
\newblock In \emph{Proceedings of the NeurIPS 2022 Competitions Track}, pp.\
  189--203. PMLR, 2023.

\bibitem[Shinn et~al.(2023)Shinn, Cassano, Gopinath, Narasimhan, and
  Yao]{shinn2023reflexion}
Shinn, N., Cassano, F., Gopinath, A., Narasimhan, K., and Yao, S.
\newblock Reflexion: Language agents with verbal reinforcement learning.
\newblock In \emph{Advances in Neural Information Processing Systems},
  volume~36, pp.\  8634--8652, 2023.

\bibitem[Thind et~al.(2026)Thind, Sun, Liang, and Yang]{thind2026optimai}
Thind, R., Sun, Y., Liang, L., and Yang, H.
\newblock {OptimAI}: Optimization from natural language using {LLM}-powered
  {AI} agents.
\newblock \emph{Journal of Machine Learning}, 5\penalty0 (4):\penalty0
  650--676, 2026.

\bibitem[Wang et~al.(2023)Wang, Wei, Schuurmans, Le, Chi, Narang, Chowdhery,
  and Zhou]{wang2023selfconsistency}
Wang, X., Wei, J., Schuurmans, D., Le, Q., Chi, E., Narang, S., Chowdhery, A.,
  and Zhou, D.
\newblock Self-consistency improves chain of thought reasoning in language
  models.
\newblock In \emph{International Conference on Learning Representations}, 2023.

\bibitem[Wang et~al.(2025)Wang, Zhu, Li, Chen, Han, Lin, Lin, Gu, Hu, Sun,
  et~al.]{wang2025bench4opt}
Wang, Z., Zhu, Z., Li, Z., Chen, C., Han, Y., Lin, Y., Lin, Z., Gu, A., Hu, X.,
  Sun, R., et~al.
\newblock {ORGEval}: Graph-theoretic evaluation of {LLM}s in optimization
  modeling.
\newblock \emph{arXiv preprint arXiv:2510.27610}, 2025.

\bibitem[Wei et~al.(2022)Wei, Wang, Schuurmans, Bosma, Ichter, Xia, Chi, Le,
  and Zhou]{wei2022cot}
Wei, J., Wang, X., Schuurmans, D., Bosma, M., Ichter, B., Xia, F., Chi, E.~H.,
  Le, Q.~V., and Zhou, D.
\newblock Chain-of-thought prompting elicits reasoning in large language
  models.
\newblock In \emph{Advances in Neural Information Processing Systems},
  volume~35, pp.\  24824--24837, 2022.

\bibitem[Williams(2013)]{williams2013model}
Williams, H.~P.
\newblock \emph{Model Building in Mathematical Programming}.
\newblock John Wiley \& Sons, 2013.

\bibitem[Xiao et~al.(2024)Xiao, Zhang, Wu, Xu, Wang, Han, Fu, Zhong, Zeng,
  Song, et~al.]{xiao2024chain}
Xiao, Z., Zhang, D., Wu, Y., Xu, L., Wang, Y., Han, X., Fu, X., Zhong, T.,
  Zeng, J., Song, M., et~al.
\newblock {Chain-of-Experts}: When {LLM}s meet complex operations research
  problems.
\newblock In \emph{International Conference on Learning Representations}, pp.\
  48519--48537, 2024.

\bibitem[Xiao et~al.(2025)Xiao, Xie, Xu, Guan, Zhu, Han, Fu, Yu, Wu, Shi,
  et~al.]{xiao2025survey}
Xiao, Z., Xie, J., Xu, L., Guan, S., Zhu, J., Han, X., Fu, X., Yu, W., Wu, H.,
  Shi, W., et~al.
\newblock A survey of optimization modeling meets {LLM}s: Progress and future
  directions.
\newblock In \emph{Proceedings of the Thirty-Fourth International Joint
  Conference on Artificial Intelligence}, pp.\  10742--10750, 2025.

\bibitem[Yang et~al.(2026)Yang, Zhou, Li, Su, Angeloudis, and
  Hu]{yang2025logior}
Yang, B., Zhou, Q., Li, J., Su, C., Angeloudis, P., and Hu, S.
\newblock {ORThought}: Benchmarking and automating logistics optimization
  modeling via structured {LLM} reasoning.
\newblock \emph{Artificial Intelligence for Transportation}, 6:\penalty0
  100059, 2026.

\bibitem[Yang et~al.(2025)Yang, Wang, Huang, Guo, Shi, Han, Feng, Song, Liang,
  and Tang]{yang2025optibench}
Yang, Z., Wang, Y., Huang, Y., Guo, Z., Shi, W., Han, X., Feng, L., Song, L.,
  Liang, X., and Tang, J.
\newblock {OptiBench} meets {ReSocratic}: Measure and improve {LLM}s for
  optimization modeling.
\newblock In \emph{International Conference on Learning Representations}, pp.\
  24726--24759, 2025.

\bibitem[Yao et~al.(2023)Yao, Yu, Zhao, Shafran, Griffiths, Cao, and
  Narasimhan]{yao2023tot}
Yao, S., Yu, D., Zhao, J., Shafran, I., Griffiths, T.~L., Cao, Y., and
  Narasimhan, K.
\newblock Tree of thoughts: Deliberate problem solving with large language
  models.
\newblock In \emph{Advances in Neural Information Processing Systems},
  volume~36, pp.\  11809--11822, 2023.

\bibitem[Zhai et~al.(2025)Zhai, Lawless, Vitercik, and Leqi]{zhai2025equivamap}
Zhai, H., Lawless, C., Vitercik, E., and Leqi, L.
\newblock {EquivaMap}: Leveraging {LLM}s for automatic equivalence checking of
  optimization formulations.
\newblock In \emph{International Conference on Machine Learning}, pp.\
  74288--74305. PMLR, 2025.

\bibitem[Zhang et~al.(2026)Zhang, Kang, Chen, Wang, Han, Zhong, Yuan, and
  Ma]{zhang2026sacopt}
Zhang, Y., Kang, Q., Chen, Y., Wang, Y., Han, X., Zhong, T., Yuan, M., and Ma,
  C.
\newblock {SAC-Opt}: Semantic anchors for iterative correction in optimization
  modeling.
\newblock In \emph{International Conference on Machine Learning}, pp.\
  156194--156210. PMLR, 2026.

\bibitem[Zhao et~al.(2026{\natexlab{a}})Zhao, Li, Zuo, Liu, Liu, Ma, Meng, and
  Feng]{zhao2026sage}
Zhao, R., Li, F., Zuo, Y., Liu, R., Liu, Y., Ma, Y., Meng, F., and Feng, J.
\newblock Strategy-aware optimization modeling with reasoning {LLM}s.
\newblock In \emph{International Conference on Machine Learning}, pp.\
  161670--161694. PMLR, 2026{\natexlab{a}}.

\bibitem[Zhao et~al.(2026{\natexlab{b}})Zhao, Liu, Zuo, Zhang, Han, and
  Wu]{zhao2026optiskill}
Zhao, R., Liu, R., Zuo, Y., Zhang, H., Han, X., and Wu, J.
\newblock {OptiSkill}: A hierarchical and evolving {SkillBank} for {LLM}-based
  optimization modeling.
\newblock In \emph{Proceedings of the 2026 Conference on Empirical Methods in
  Natural Language Processing}, pp.\  29946--29967, 2026{\natexlab{b}}.

\bibitem[Zhou et~al.(2026{\natexlab{a}})Zhou, Xu, Lin, and Ge]{steporlm2025}
Zhou, C., Xu, T., Lin, J., and Ge, D.
\newblock {StepORLM}: A self-evolving framework with generative process
  supervision for operations research language models.
\newblock In \emph{International Conference on Learning Representations}, pp.\
  6914--6940, 2026{\natexlab{a}}.

\bibitem[Zhou et~al.(2026{\natexlab{b}})Zhou, Zhang, Wang, Yang, Wang, and
  Hu]{zhou2026semopt}
Zhou, Z., Zhang, W., Wang, J., Yang, Y., Wang, Z., and Hu, S.
\newblock {SemOPT}: Fixing semantic errors in {LLM}-based optimization modeling
  via reward-guided search.
\newblock In \emph{Findings of the Association for Computational Linguistics:
  EMNLP 2026}, pp.\  3937--3953, 2026{\natexlab{b}}.

\end{thebibliography}
\bibliographystyle{icml2027}

\newpage
\appendix
\onecolumn
\makeatletter
\setlength{\@fptop}{0pt}
\makeatother

\section{Proofs}
\label{app:proofs}

\propcut*
\begin{proof}
Recall that $C_k = \{x : a_i^\top x \le b_i,\; i \in I_k\}$, where $I_k$ is finite and nonempty. Since $\mathcal{F}_{k-1}^{\mathrm{LP}} \neq \emptyset$, each supremum below lies in $\mathbb{R} \cup \{+\infty\}$, and
\begin{align*}
\mathcal{F}_{k-1}^{\mathrm{LP}} \cap C_k = \mathcal{F}_{k-1}^{\mathrm{LP}}
&\iff \mathcal{F}_{k-1}^{\mathrm{LP}} \subseteq C_k \\
&\iff a_i^\top x - b_i \le 0 \quad \forall i \in I_k,\; \forall x \in \mathcal{F}_{k-1}^{\mathrm{LP}} \\
&\iff \sup_{x \in \mathcal{F}_{k-1}^{\mathrm{LP}}} (a_i^\top x - b_i) \le 0 \quad \forall i \in I_k \\
&\iff \delta_k = \max_{i \in I_k} \sup_{x \in \mathcal{F}_{k-1}^{\mathrm{LP}}} (a_i^\top x - b_i) \le 0.
\end{align*}
For any $\hat{x} \in \mathcal{F}_{k-1}^{\mathrm{LP}}$, we have $\sup_{x \in \mathcal{F}_{k-1}^{\mathrm{LP}}}(a_i^\top x - b_i) \ge a_i^\top \hat{x} - b_i$ for each $i \in I_k$. Taking the maximum over $i \in I_k$ gives $\delta_k \ge \max_{i \in I_k}(a_i^\top \hat{x} - b_i)$.
\end{proof}

\medskip
\propiis*
\begin{proof}
View each stack as its set of constraints and variable bounds over the variables of $S_k$, and let $\mathcal{F}(T)$ be the feasible set of any subset $T$. Adding constraints can only shrink the feasible set: if $T_1 \subseteq T_2$, then $\mathcal{F}(T_2) \subseteq \mathcal{F}(T_1)$. Because $\mathcal{I}_k$ is an IIS of $S_k$, we have $\mathcal{F}(\mathcal{I}_k) = \emptyset$.

Suppose $k \notin \mathcal{I}_k$. Then $\mathcal{I}_k \subseteq S_{k-1}$. Since $\mathcal{F}_{k-1} \neq \emptyset$ and any bounds on new variables in $C_k$ belong to $C_k$, we still have $\mathcal{F}(S_{k-1}) \neq \emptyset$. This gives $\emptyset \neq \mathcal{F}(S_{k-1}) \subseteq \mathcal{F}(\mathcal{I}_k) = \emptyset$, a contradiction. Thus $k \in \mathcal{I}_k$.

Now let $\tilde{S}_k$ be any modified stack that keeps all blocks $C_j$ ($j \in \mathcal{I}_k$) unchanged. Then $\mathcal{I}_k \subseteq \tilde{S}_k$, so $\mathcal{F}(\tilde{S}_k) \subseteq \mathcal{F}(\mathcal{I}_k) = \emptyset$. Restoring feasibility thus requires relaxing or removing at least one block $C_j$ with $j \in \mathcal{I}_k$.
\end{proof}

\medskip
\propround*
\begin{proof}
Let $\mathcal{F}_{\mathrm{sub}} = \{x \in \mathcal{F}_{\mathrm{rel}} : x_I = \tilde{x}_I\}$. Since $\tilde{x}_I = \mathrm{round}(\hat{x}_I) \in \mathbb{Z}^{n_i}$ and $\epsilon_{\mathrm{int}} > 0$, we have $\mathcal{F}_{\mathrm{sub}} \subseteq \mathcal{F} \subseteq \mathcal{F}_{\epsilon_{\mathrm{int}}}$. Taking suprema of $f$ with $\sup \emptyset = -\infty$ gives $z_{\mathrm{int}} = \sup_{x \in \mathcal{F}_{\mathrm{sub}}} f(x) \le \sup_{x \in \mathcal{F}} f(x) = z^*$.

Now suppose $\hat{x}$ maximizes $f$ over $\mathcal{F}_{\epsilon_{\mathrm{int}}}$ with $\hat{x}_I \in \mathbb{Z}^{n_i}$ and $z_{\mathrm{MIP}} = f(\hat{x})$. Then $\hat{x} \in \mathcal{F}_{\mathrm{rel}}$ and $\tilde{x}_I = \mathrm{round}(\hat{x}_I) = \hat{x}_I$, so $\hat{x} \in \mathcal{F}_{\mathrm{sub}}$. Together with $\mathcal{F}_{\mathrm{sub}} \subseteq \mathcal{F} \subseteq \mathcal{F}_{\epsilon_{\mathrm{int}}}$, this gives
\begin{equation*}
z_{\mathrm{MIP}} = f(\hat{x}) \le z_{\mathrm{int}} \le z^* \le \sup_{x \in \mathcal{F}_{\epsilon_{\mathrm{int}}}} f(x) = z_{\mathrm{MIP}},
\end{equation*}
so $z_{\mathrm{int}} = z^* = z_{\mathrm{MIP}}$.
\end{proof}

\section{Experimental Details}
\label{app:details}

\subsection{Benchmarks}
\label{app:benchmarks}

We evaluate all methods on eight public optimization benchmarks totaling 1,642 instances (\cref{tab:benchmark_stats}). Five benchmarks use the cleaned splits released with SIRL~\citep{chen2025sirl}: NL4Opt~\citep{ramamonjison2023nl4opt}, MAMO-EasyLP and MAMO-ComplexLP~\citep{huang2024mamo}, IndustryOR~\citep{huang2024orlm}, and OptMath~\citep{lu2025optmath} (1,356 instances in total). The other three benchmarks add external data files and broader problem types (286 instances): ComplexOR~\citep{xiao2024chain} from the cleaned LLM4OR split~\citep{xiao2025survey}, the full LogiOR release~\citep{yang2025logior}, and the 176 optimal instances with published objectives from the 394-row Bench4Opt release~\citep{wang2025bench4opt}. For \cref{tab:problem_types}, we group all 1,642 instances into five disjoint classes: LP (321), ILP (1,078), MILP (172), NLP (52, including QP and SOCP), and Infeasible (19). We take infeasible labels directly from the benchmark ground truth. For LogiOR, Bench4Opt, and ComplexOR, we use the published problem types or reference code. For the remaining five benchmarks, we determine the class from the Gurobi model structure of verified passing runs (or all solved runs if no run passes).

\begin{table}[!htbp]
\centering
\caption{Summary of the eight evaluation benchmarks. \textit{Raw} is the original test split size, \textit{Eval.} is the number of evaluated instances, \textit{Infeas.} is the number of infeasible instances, and \textit{Ext.\ Data $D$} indicates whether external data files are provided.}
\label{tab:benchmark_stats}
\vskip 0.08in
\begin{small}
\begingroup
\setlength{\tabcolsep}{4.8pt}
\renewcommand{\arraystretch}{1.0}
\begin{tabularx}{\textwidth}{@{}lXrrrc l r@{}}
\toprule
Benchmark & Upstream Split & Raw & Eval. & Infeas. & Ext.\ Data $D$ & Problem Types & Mean Words \\
\midrule
NL4Opt & \multirow{5}{*}{SIRL cleaned} & 289 & 245 & 17 & No & LP, MILP & 100.1 \\
MAMO-E & & 652 & 642 & 1 & No & LP, MILP & 168.1 \\
MAMO-C & & 211 & 203 & 1 & No & LP, MILP & 321.4 \\
IndustryOR & & 100 & 100 & 0 & No & LP, MILP, NLP & 182.1 \\
OptMath & & 166 & 166 & 0 & No & LP, MILP, QP, SOCP & 494.6 \\
\midrule
ComplexOR & LLM4OR cleaned & 37 & 18 & 0 & Yes & LP, MILP & 113.9 \\
LogiOR & Full release & 92 & 92 & 0 & No & LP, MILP, QP, SOCP, NLP & 230.5 \\
Bench4Opt & Published-opt.\ subset & 394 & 176 & 0 & Yes & LP, MILP & 337.8 \\
\midrule
\textbf{Overall} & -- & -- & \textbf{1,642} & \textbf{19} & \textbf{194} & LP, MILP, QP, SOCP, NLP & \textbf{231.8} \\
\bottomrule
\end{tabularx}
\endgroup
\end{small}
\vskip -0.05in
\end{table}

\paragraph{Reference Objective Fixes.}
Checking the reference models in these splits found five instances where the published objective does not match the exact optimum (\cref{tab:objective_fixes}). Four are in ComplexOR (\texttt{cell\_tower}, \texttt{dietu\_problem}, \texttt{prod}, and \texttt{steel4}), where the published numbers are suboptimal or infeasible ($66$ vs.\ $167/3$ on \texttt{prod}). One is in LogiOR (\texttt{prob\_011}), a continuous 2-center Euclidean location problem. Its reference script uses a non-convex Big-$M$ model ($M = 20{,}000$) under default Gurobi tolerances and stops early at $35.351709$, whereas the exact optimum is $25\sqrt{2} \approx 35.355339$. We update only these five reference values and keep all instances for every method.

\begin{table}[!htbp]
\centering
\caption{Five solver-verified reference objective fixes in ComplexOR and LogiOR.}
\label{tab:objective_fixes}
\vskip 0.08in
\begin{small}
\begingroup
\setlength{\tabcolsep}{5.2pt}
\renewcommand{\arraystretch}{1.0}
\renewcommand{\tabularxcolumn}[1]{m{#1}}
\begin{tabularx}{\textwidth}{@{}llrrX@{}}
\toprule
Benchmark & Instance ID & Published & Verified Opt. & Cause of Discrepancy \\
\midrule
\multirow{4}{*}{ComplexOR}
  & \texttt{cell\_tower} & 200 & 250 & Suboptimal label (site 0 covers 250 within budget 4; site 1 covers 200). \\
  & \texttt{dietu\_problem} & 45.0 & 41.0 & Suboptimal label ($x = (16, 0, 6)$ satisfies all bounds at cost 41.0). \\
  & \texttt{prod} & 66 & 55.666667 & Infeasible label; exact LP optimum is $167/3$ at $x = (4, 7/6, 3)$. \\
  & \texttt{steel4} & 110 & 130.0 & Suboptimal label ($x = (5, 4)$ satisfies both stages at profit 130.0). \\
\midrule
LogiOR & \texttt{prob\_011} & 35.351709 & 35.355339 & Early stop on Big-$M$ ($M=20{,}000$) MIQCP; exact optimum is $25\sqrt{2}$. \\
\bottomrule
\end{tabularx}
\endgroup
\end{small}
\vskip -0.05in
\end{table}

\subsection{Evaluation Setup and Hyperparameters}
\label{app:hyperparams}

\paragraph{Evaluation Protocol.}
Each generated script runs in an isolated subprocess with a 60\,s time limit and $\texttt{MIPGap} = 10^{-8}$. Models receive only the problem text and, for ComplexOR and Bench4Opt, the external data file. Reference models, reference objectives, and NL4Opt answer-side fields are excluded from inference. On the 1,623 feasible instances, a script passes if the solver returns \texttt{OPTIMAL} and its objective $\hat{z}$ satisfies $|\hat{z} - z^*| \le \max(10^{-5}\max(|\hat{z}|, |z^*|),\, 10^{-6})$. Following \citet{chen2025sirl}, the 19 infeasible instances (labeled ``No Best Solution'' or ``$-9999$'') pass if and only if the solver returns \texttt{INFEASIBLE}. For nine-seed scaling, Zero-Shot, Self-Debugging, and \orkernel{} each run nine independent seeds on DeepSeek-V4.1-Flash-1017. Maj@$K$ groups optimal objectives within tolerance $10^{-4}$ and averages over all $\binom{9}{K}$ subsets for $K \in \{1, 3, 5, 7, 9\}$. Pass@$K$ computes the exact subset-averaged pass rate. \orkernel{} uses the fixed hyperparameters and solver tolerances in \cref{tab:hyperparams} across all benchmarks and models. Blocks with more than 128 linear rows and no witness are committed as structural updates.

\begin{table}[!htbp]
\centering
\caption{Fixed \orkernel{} hyperparameters and solver tolerances.}
\label{tab:hyperparams}
\vskip 0.08in
\begin{small}
\begingroup
\setlength{\tabcolsep}{0pt}
\renewcommand{\arraystretch}{1.0}
\begin{tabular}{@{}l@{\hspace{2.2em}}l@{\hspace{2.6em}}r@{}}
\toprule
Component & Parameter & Value \\
\midrule
\multirow{5}{*}{Search \& Budgets}
  & Maximum constraint blocks ($m_{\max}$) & $10$ \\
  & Retries and repair rounds (skeleton, $R$, $T$) & $2$ \\
  & Compact IIS threshold ($L_{\max}$) & $6$ \\
  & Maximum total kernel commits & $36$ \\
  & Maximum output tokens per stage & $24{,}576$ \\
\midrule
\multirow{5}{*}{Stage~2 Incremental Kernel}
  & Per-step solve timeout & $5\,\mathrm{s}$ \\
  & Cut-effectiveness LP timeout & $1\,\mathrm{s}$ \\
  & Representative / maximum rows probed per block & $16$ / $128$ \\
  & Feasibility and cut tolerance ($\tau$) & $10^{-6}$ \\
  & Auxiliary witness box bound & $10^{6}$ \\
\midrule
\multirow{6}{*}{Stage~3 Terminal Audit}
  & Terminal solve timeout & $15\,\mathrm{s}$ \\
  & Terminal optimality gap & $10^{-8}$ \\
  & Maximum primal violation & $10^{-5}$ \\
  & Integrality probe timeout & $2\,\mathrm{s}$ \\
  & Rounding-bleed and cone shift threshold & $10^{-4}$ \\
  & Integrality sensitivity shift threshold & $10^{-5}$ \\
\bottomrule
\end{tabular}
\endgroup
\end{small}
\vskip -0.05in
\end{table}

\paragraph{Baselines and Environment.}
We evaluate six general LLMs with Gurobi~14.0.0 using a 24,576-token output limit per stage and reasoning enabled. DeepSeek-V4.1-Flash-1017, GLM-5.3-Flash, Claude-Sonnet-5.5, GPT-6.1-Sol, and Qwen3.5-9B use high reasoning effort, and Qwen4-35B-A3B uses its default thinking mode. All models decode at temperature $0.6$, except Claude-Sonnet-5.5, which uses the API default. The four fine-tuned baselines use their official prompts: ORLM-LLaMA-3-8B (4,096 tokens) and StepORLM-Qwen3-8B (8,192 tokens) use COPT~8.0.3, and OptMATH-Qwen2.5-32B and SIRL-Gurobi32B (8,192 tokens each) use Gurobi. These four models and Qwen3.5-9B run locally in bfloat16 via vLLM on one NVIDIA A100-80GB GPU with top-$p = 0.95$.

All inference-time baselines run on DeepSeek-V4.1-Flash-1017 with the same Gurobi verifier. Self-Debugging runs up to 4 full-script repair rounds using tracebacks, solver status, and Gurobi IIS constraint names (20\,s IIS limit). Chain-of-Experts uses its 7-expert setup with up to 3 expert calls per trial and 3 reflection trials. OptiMUS-0.3 uses its 6-stage workflow with up to 3 debug retries. OptiTree queries its pre-built modeling tree with recursive routing and up to 3 debug retries.

\subsection{Prompts}
\label{app:prompts}

Each \orkernel{} call sends a system prompt and a user message. The system prompt concatenates the shared prefix with the stage instructions below. The user message includes the problem text, an external-data flag, the committed Python blocks, and the current solver output or clause list. Prompts~1--6 list the templates used in our code, including the Zero-Shot prompt that shares the same Gurobi rules. In these templates, Phase~0, Phase~1, and Phase~2 refer to Stages~1, 2, and 3 in \cref{sec:method}.

\begin{promptbox}{Prompt 1: Shared System Prefix (Prepended to All OR-Kernel Stages)}
You are an expert operations research modeler operating inside OR-Kernel, an interactive stateful Gurobi Polyhedral Kernel (analogous to Lean 4 tactics for optimization modeling).

Shared Gurobi Modeling Rules:
- If preloaded instance data is provided as `data`, access the global variable `data` directly without importing or redefining it; otherwise transcribe exact parameters from the problem text without rounding intermediate ratios.
- Set each variable's `vtype` (`GRB.BINARY`, `GRB.INTEGER`, or `GRB.CONTINUOUS`) and bounds (`lb`, `ub`) strictly from problem semantics and physical divisibility.
- Use `<=`, `>=`, or `==` for constraints, and use quadratic expressions or Gurobi general constraints (indicator, max/min, abs) whenever required by exact problem logic.
- Operate on the top-level Gurobi variable named `model` outside any function or class (using the pre-initialized `model`, `gp`, `GRB`, `np`, `math`), and never call `optimize()` or perform file/network I/O.

Core Kernel Discipline:
- Every response MUST be a single valid JSON object matching the exact schema requested by the current phase instructions at the end of the prompt, with raw Python code inside string fields (no Markdown fences).
- Never duplicate simple `lb`/`ub` bounds as redundant separate clauses, never drop mandatory constraints, and always respect exact physical units, index alignment, convex conic bounds (`lb=0.0` on SOCP epigraph vars `||y||_2 <= t`), and tight mathematical formulations (tight physical Big-M bounds or `addGenConstrIndicator` instead of loose `1e5`/`1e6`, symmetry breaking on identical vehicles/bins/machines when helpful, continuous auxiliary time/load variables where mathematically valid).
\end{promptbox}

\begin{promptbox}{Prompt 2: Stage 1 (Plan and Base Skeleton)}
### CURRENT PHASE: PHASE 0 — Decompose & Skeleton Commit

Your job in Phase 0 is to:
1. Analyze the problem statement, exact numerical parameters, units, index sets, physical divisibility (binary vs integer vs continuous), and objective direction (minimize vs maximize).
2. Decompose ALL operational requirements and constraints into a compact, ordered list of cohesive atomic clauses `clauses`:
   - Keep decomposition COHESIVE: for simple linear models (<= 4 plain linear inequalities with no routing/scheduling/multi-period/logical disjunctions), group them into **1–2 cohesive clauses** (never over-fragment into tiny single-line blocks); reserve **3–6 clauses** for genuinely multi-mechanism industrial/routing/scheduling/logical problems.
   - Order clauses naturally so capacity/demand/balance clauses that close open unbounded rays come early, followed by linking/logical/routing/boundary clauses.
   - Every single constraint and logical rule from the problem MUST be assigned to a clause.
   - Do NOT create a separate clause solely to restate simple variable lower/upper bounds (`lb`, `ub`) already enforced directly inside Block 0's `addVar`/`addVars`.
3. Write `skeleton_code` (Block 0): clean native `gurobipy` Python code that:
   - Uses the pre-initialized global `model` (`gp`, `GRB`, `np`, `math` already imported).
   - Declares parameters (reading `data` directly if provided; transcribing exact fractions/values if not), ALL primary decision variables with meaningful names and exact physical domains (`GRB.BINARY`/`GRB.INTEGER`/`GRB.CONTINUOUS`) & intrinsic bounds (`lb`, `ub`), and sets `model.setObjective(..., GRB.MINIMIZE or GRB.MAXIMIZE)`.
   - For Second-Order Cone constraints (`||y||_2 <= t`), ALWAYS set `lb=0.0` on the cone epigraph variable `t` so the cone stays convex; for disjunctive/logical constraints, derive tight physical Big-M bounds (NEVER use arbitrary `1e5`/`1e6` that cause solver integrality-tolerance bleed) or use `model.addGenConstrIndicator(...)`.
   - Keeps Block 0 focused on parameters, primary variables, and objective (do NOT cram the listed `clauses` into Block 0 — later blocks may also declare local auxiliary variables when needed).

Return ONLY one valid JSON object with exact keys:
{
  "problem_summary": "1-2 sentence mathematical paradigm & units summary",
  "objective_sense": "minimize" or "maximize",
  "skeleton_description": "Short summary of Block 0 variables & objective",
  "skeleton_code": "Raw Python code for Block 0 (no markdown fences)",
  "clauses": [
    {
      "clause_id": "C1",
      "description": "Concise operational rule(s) to enforce in this block",
      "target_vars": ["primary variable names touched by this clause"]
    }
  ]
}
\end{promptbox}

\begin{promptbox}{Prompt 3: Stage 2 (Incremental Block Synthesis)}
### CURRENT PHASE: PHASE 1 — Incremental Tactic Step

Implement ONLY the SINGLE target clause requested in `Target Clause to Implement NOW`, using the already-committed Python blocks (all their variables, parameters, dicts, and `model` are live in scope!).

Strict rules:
1. Do NOT re-create `model`, do NOT re-declare already-declared primary variables, and do NOT call `model.optimize()`.
2. You MAY declare new local auxiliary variables (with exact `vtype`, `lb`, `ub`) needed for this clause (and update `model.setObjective(...)` ONLY if this clause genuinely introduces a new cost/revenue term on an auxiliary variable).
3. Double-check inequality directions (`<=` vs `>=` vs `==`), units, boundary periods, and index loops so no empty loop or reversed inequality occurs.
4. For logical/nonlinear rules, use tight valid Big-M bounds (derived from exact problem bounds — neither too loose for MIP solving nor too small to clip optima) or Gurobi general constraints (`addGenConstrIndicator`, `addGenConstrMax`, `addGenConstrMin`, `addGenConstrAbs`) or quadratic expressions as needed.
5. Inspect the Kernel's `UnbdRay` frontier and `Witness x*`: make sure this clause closes relevant open rays or eliminates any illegal structure visible in `x*`.

Return ONLY one valid JSON object with exact keys:
{
  "reasoning_note": "Brief mathematical verification of signs, units, bounds, and index alignment",
  "code": "Raw Python snippet for this single clause block (no markdown fences)"
}
\end{promptbox}

\begin{promptbox}{Prompt 4: Stage 2 (Diagnostic Repair and Targeted Rollback)}
### CURRENT PHASE: PHASE 1 — Kernel Rejection Repair / Targeted Rollback

Your previous candidate block was REJECTED (rolled back via `pop()`) by the Polyhedral Kernel because a formal mathematical or execution alert fired!

Read the Kernel Alert carefully:
- `SYNTAX_ERROR` / `RUNTIME_ERROR` / `SIZE_LIMIT`: Fix the Python/Gurobi API, indexing, or compact formulation size issue cleanly.
- `EMPTY_NOOP`: Your code added 0 variables, 0 constraints, and 0 objective/bound edits (empty loop or mismatched index filter). Fix it so the clause actually adds constraints.
- `CAUSAL_INFEASIBLE`: The model was feasible before this block and became INFEASIBLE immediately upon adding this block! Inspect the exact 1-step Incremental IIS (`current_block_constrs` vs `prior_block_conflicts` and `var_bound_conflicts`):
  * **DEFAULT ASSUMPTION (99% of cases are modeling bugs!)**: Reversed inequality (`<=` vs `>=`), wrong sign/unit/index/loop range, over-tight bound, or wrong prior block:
    - If the mistake is in the CURRENT block, choose `"action": "revise_current"`.
    - If the Incremental IIS reveals an EARLIER committed block `j` has a wrong bound/sign/index/domain, choose `"action": "replace_prior"` with `target_block_id = j`, corrected `prior_code`, AND compatible `code` for the current block!
  * **RARE EXCEPTION (`"action": "certify_infeasible"`)**: ONLY if the algebraic IIS is a compact elementary contradiction (typically 2–4 rows/bounds) where you can verify an airtight elementary numerical contradiction directly from the raw stated numbers in the problem text (e.g., two explicit bounds/requirements directly yield `L > U` with zero ambiguity). NEVER choose `certify_infeasible` simply because a complex multi-index, cutting-stock, scheduling, routing, or Big-M formulation became infeasible — that is almost certainly a modeling/indexing/equality-vs-inequality/Big-M bug that MUST be repaired via `revise_current` or `replace_prior`!
- `REDUNDANT_CUT` (delta_k <= 0): Exact LP max-violation probing over F_{k-1}^LP proved EVERY linear constraint in your block cuts ZERO LP-feasible points!
  * FIRST suspect a bug: reversed inequality (`<=` vs `>=`), dead variable, loose constant, or wrong formula -> fix with `"action": "revise_current"`.
  * ONLY if mathematically genuinely implied by earlier tighter constraints, choose `"action": "revise_current"` with `"confirmed_implied": true` OR `"action": "skip_redundant"`.

Return ONLY one valid JSON object with exact keys:
{
  "diagnosis": "Concise root-cause diagnosis grounded in the Kernel Alert / IIS / Cut probe",
  "action": "revise_current" | "replace_prior" | "skip_redundant" | "certify_infeasible",
  "confirmed_implied": false,
  "target_block_id": null,
  "prior_code": null,
  "code": "Raw Python code for the current block (required for revise_current and replace_prior; optional/null for skip_redundant or certify_infeasible)"
}
\end{promptbox}

\begin{promptbox}{Prompt 5: Stage 3 (Event-Driven Terminal Audit)}
### CURRENT PHASE: PHASE 2 — Event-Driven Polyhedral, Conic & Duality Interrupt Audit

The deterministic Gurobi Polyhedral & Conic Kernel raised one or more high-precision alerts on the assembled model. Audit the committed block stack and the Terminal Audit Report against EVERY sentence, physical unit, and parameter in the problem statement!

1. Hard Deterministic Alerts (MUST FIX — `"action": "accept"` is REJECTED while unresolved):
   - `DROPPED_CLAUSES`: A planned clause failed to commit in Phase 1 — enforce it cleanly via `patch_block`, `patch_blocks`, or `append_block`.
   - `TERMINAL_UNBOUNDED` / `TERMINAL_NON_OPTIMAL` / `EMPTY_OBJECTIVE`: Model is not cleanly finite optimal or has an empty objective — fix missing bounds, objective, or infeasibility.
   - `PRIMAL_VIOLATION_EXCEEDED`: Solver returned OPTIMAL with excessive constraint residual `MaxVio > 1e-5` (will fail strict numerical verification!). Tighten conditioning: replace loose Big-M bounds, rescale extreme coefficients, or for Euclidean norm/QCP constraints use exact `model.addGenConstrNorm(...)` / tighten `model.Params.BarQCPConvTol = 1e-9` and `model.Params.FeasibilityTol = 1e-9`.
   - `INTEGRALITY_TOLERANCE_BLEED`: Exact integer-rounding stability probe PROVED that sub-tolerance binary/integer residuals (`~1e-5`) exploited an oversized artificial Big-M (`M * IntFeasTol >= 1`) to neutralize disjunctive constraints! Replace oversized Big-M (`1e5`/`1e6`) with tight physical bounds derived from the instance horizon or exact `model.addGenConstrIndicator(...)` (use `patch_blocks` if both Block 0's `M` and a constraint block must update together).
   - `NONCONVEX_LORENTZ_CONE`: Conic convexity probe PROVED that Lorentz-cone epigraph variable(s) (`||y||_2 <= t`) have `lb < 0`, turning a convex SOCP into a non-convex double-cone! Patch the variable lower bound(s) to `lb=0.0` (and remove unnecessary `NonConvex=2`).
   - `TERMINAL_TIME_LIMIT`: Solver failed to prove optimality within the terminal budget — inspect `Incumbent`, `BestBound`, `MIPGap`, `BinVars`, `IntVars`, `QConstrs`:
     * For MIPs: tighten formulation (use `patch_blocks` when updating variables and constraints together: tight Big-M, symmetry breaking for identical vehicles/bins/machines, relax unnecessary INTEGER auxiliary time/load vars to CONTINUOUS, compact 2-index/pattern formulations).
     * For continuous QCQP/SOCPs (`BinVars=0, IntVars=0`): restore convexity (`lb=0.0` on Lorentz-cone variables, eliminate non-convex bilinear forms).

2. Analytical & Domain Soft Alerts (VERIFY carefully against the problem text; patch ONLY if a genuine discrepancy exists, otherwise `"action": "accept"`):
   - `CERTIFIED_INFEASIBLE`: Audit EVERY algebraic IIS equation and variable bound word-for-word against the problem text: accept ONLY if the stated problem itself is genuinely contradictory; if any sign, `==` vs `>=`, bound, unit, or domain was mistranscribed, fix it via `patch_block` / `patch_blocks`!
   - `UNUSED_DATA_KEYS`: Check the reported type/shape/range of every unread `data` key — if it is a real quantitative model parameter (not redundant metadata), incorporate it accurately!
   - `FRACTIONAL_INTEGRALITY_SENSITIVITY`: Continuous variable(s) took strictly fractional values AND tightening to INTEGER changes `z*`.
     * If those variables represent discrete countable entities (pills, units, items, products, servings, containers, workers, vehicles, trips, shipments, machines, batches), you MUST patch Block 0 to `GRB.INTEGER`!
     * Keep `GRB.CONTINUOUS` only when the quantity is genuinely continuously divisible (time/hours/minutes, money, weight/kg/tons, volume/liters, area/acres, percentages, speed, continuous flow).
   - **Duality & Envelope Sensitivity Certificate (`pi* = d(z*)/d(b_i)`, `d(z*)/d(A_ij) = -pi* * x_j*`)**: Use binding equations and Envelope derivative signs to cross-check units, rate inversions, and missing multipliers whenever auditing an alert.

ZERO-REGRESSION DISCIPLINE:
- Do NOT rewrite working blocks for style, and NEVER invent constraints absent from the problem statement!
- Use `"patch_block"` for a single-block surgical fix, `"patch_blocks"` when 2+ blocks (e.g. Block 0 variables/M + constraint block) must change atomically together, `"append_block"` for a missing clause, or `"accept"` when no hard alerts remain and every soft alert is verified benign.

Return ONLY one valid JSON object with exact keys:
{
  "audit_notes": "Concise verification of alerts, witness x*, duality/conic/bleed certificates, and exact fix rationale",
  "action": "accept" | "patch_block" | "patch_blocks" | "append_block",
  "target_block_id": null,
  "clause_id": null,
  "description": null,
  "code": null,
  "patches": null
}
Note: For `"patch_blocks"`, set `"patches"` to `[{"target_block_id": 0, "description": "...", "code": "..."}, ...]`.
\end{promptbox}

\begin{promptbox}{Prompt 6: Zero-Shot Baseline System Prompt}
Formulate the operations research problem as an optimization model and implement it in Python using gurobipy.

Reason carefully through the problem structure, unit consistency, variable domains and bounds, coupling logic, and index sets before writing the final answer. After thinking, output ONLY two tagged sections in this exact order:

<model>
Write a concise, self-consistent mathematical formulation in order:
- Sets and indices
- Parameters
- Decision variables and their exact domains (binary, integer, or continuous, with bounds)
- Objective function (explicitly state minimize or maximize)
- Constraints
</model>

<python>
- Provide one complete, self-contained gurobipy program that implements the mathematical model.
- If preloaded instance data is provided as `data`, access the global variable `data` directly without importing or redefining it; otherwise transcribe exact parameters from the problem text without rounding intermediate ratios.
- Set each variable's `vtype` (`GRB.BINARY`, `GRB.INTEGER`, or `GRB.CONTINUOUS`) and bounds (`lb`, `ub`) strictly from problem semantics and physical divisibility.
- Use `<=`, `>=`, or `==` for constraints, and use quadratic expressions or Gurobi general constraints (indicator, max/min, abs) whenever required by exact problem logic.
- Assign the constructed model to a top-level variable named `model` outside any function or class, and stop without calling `optimize()` or performing I/O.
</python>

Put raw Python code directly inside <python>, without Markdown fences.
\end{promptbox}

\clearpage
\section{Additional Results}
\label{app:results}

\subsection{Nine-Seed Results}
\label{app:scaling_results}

\cref{tab:appendix_9seed} lists nine-seed Pass@1 (mean $\pm$ std) on each benchmark for DeepSeek-V4.1-Flash-1017. Across the nine seeds, \orkernel{} scores higher than Zero-Shot on every seed and averages $82.2\%$ Macro ($85.7\%$ Micro).

\begin{table}[!htbp]
\centering
\caption{Nine-seed Pass@1 (\%) on DeepSeek-V4.1-Flash-1017 (mean $\pm$ std; best per column in \textbf{bold}).}
\label{tab:appendix_9seed}
\vskip 0.08in
\begin{small}
\begingroup
\setlength{\tabcolsep}{3.4pt}
\setlength{\aboverulesep}{0pt}
\setlength{\belowrulesep}{0pt}
\renewcommand{\arraystretch}{1.0}
\begin{tabularx}{\textwidth}{Xcccccccccc}
\toprule
Method & NL4Opt & MAMO-E & MAMO-C & IndOR & OptMath & CompOR & LogiOR & B4Opt & Macro & Micro \\
\midrule
Zero-Shot & 89.1{\scriptsize$\pm$0.7} & 92.0{\scriptsize$\pm$0.5} & 72.7{\scriptsize$\pm$0.9} & 72.8{\scriptsize$\pm$3.4} & 44.5{\scriptsize$\pm$1.3} & 90.1{\scriptsize$\pm$3.7} & 70.9{\scriptsize$\pm$1.8} & 80.4{\scriptsize$\pm$1.6} & 76.6{\scriptsize$\pm$0.9} & 80.7{\scriptsize$\pm$0.5} \\
Self-Debugging & 90.0{\scriptsize$\pm$0.7} & 93.2{\scriptsize$\pm$0.5} & 73.8{\scriptsize$\pm$0.8} & 75.3{\scriptsize$\pm$2.1} & 55.3{\scriptsize$\pm$1.6} & 90.7{\scriptsize$\pm$3.9} & 73.9{\scriptsize$\pm$1.5} & \textbf{81.8}{\scriptsize$\pm$1.7} & 79.3{\scriptsize$\pm$0.7} & 83.1{\scriptsize$\pm$0.4} \\
\rowcolor{orkernelbg}
\textbf{\orkernel{}} (Ours) & \textbf{93.9}{\scriptsize$\pm$0.6} & \textbf{94.1}{\scriptsize$\pm$0.5} & \textbf{81.0}{\scriptsize$\pm$1.6} & \textbf{79.1}{\scriptsize$\pm$2.3} & \textbf{60.0}{\scriptsize$\pm$1.9} & \textbf{93.2}{\scriptsize$\pm$4.6} & \textbf{74.8}{\scriptsize$\pm$1.6} & 81.6{\scriptsize$\pm$1.1} & \textbf{82.2}{\scriptsize$\pm$0.6} & \textbf{85.7}{\scriptsize$\pm$0.5} \\
\bottomrule
\end{tabularx}
\endgroup
\end{small}
\vskip -0.05in
\end{table}

\subsection{Case Study}
\label{app:case_study}

\begin{figure}[!htbp]
\centering
\includegraphics[width=\textwidth]{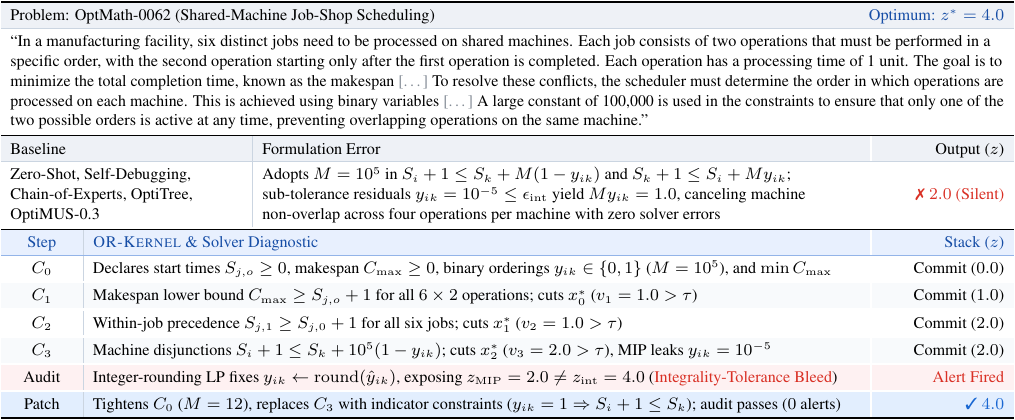}
\caption{Stage~3 integer-rounding case study on OptMath-0062 ($z^* = 4.0$): \orkernel{} catches Big-$M$ bleed ($2.0$) and recovers $4.0$ ($v_k$ denotes the witness violation).}
\label{fig:case_study_optmath}
\vskip -0.08in
\end{figure}

\cref{fig:case_study_optmath} traces OptMath-0062, a job-shop scheduling problem with six two-operation jobs of unit duration ($z^* = 4.0$). The problem text specifies a big constant of $100{,}000$, and all five inference-time baselines use $M = 10^5$. Under Gurobi's integer tolerance ($\epsilon_{\mathrm{int}} = 10^{-5}$), setting $y_{ik} = 10^{-5}$ gives $M y_{ik} = 1.0$, canceling machine non-overlap and returning an invalid makespan of $2.0$ (\texttt{OPTIMAL}). In Stage~3, integer rounding (\cref{eq:int_rounding}) detects $z_{\mathrm{MIP}} = 2.0 \neq z_{\mathrm{int}} = 4.0$, and the auditor patches $C_0$ ($M = 12$) and $C_3$ (indicator constraints) to recover $4.0$.

\end{document}